\documentclass[conference]{IEEEtran}
\usepackage{times}
\usepackage[numbers]{natbib}
\usepackage{multicol}
\usepackage[bookmarks=true]{hyperref}
\usepackage{graphicx}
\usepackage{booktabs}
\usepackage{amsmath,amssymb}
\usepackage{xcolor}
\usepackage{colortbl}
\usepackage{multirow}
\usepackage{longtable}

\newcommand{\bench}{LIBERO-Lens}
\newcommand{\pifive}{$\pi_{0.5}$}

\begin{document}
\bstctlcite{BSTcontrol}

\title{LIBERO-Lens: Benchmarking Vision-Language-Action Models under Lens Contamination}

\author{Shangquan Sun, Ting Gong, Zhirui Liu, Jiangang Wang, Xinran Qin, Aiping Zhang, Wenqi Ren, Xiaochun Cao\\[2pt]
Sun Yat-sen University \qquad Tsinghua University\\[2pt]
\small Code, contamination seeds, and evaluation logs: \url{https://github.com/sgstq0811/libero-lens}}

\maketitle

\begin{abstract}
Robot cameras look through lenses and covers that collect water drops, condensation, and dust. Such contamination stays on the lens for a whole episode and can differ between the external and the wrist camera, yet robustness benchmarks for vision-language-action (VLA) models perturb whole frames or the scene. We introduce \bench{}, a benchmark that adds seeded, lens-attached contamination to LIBERO while keeping its tasks, initial states, dynamics, and official success criterion. It renders raindrops, condensation, and dust at three severities with two separately implemented renderers, plus a raindrop level matched to real photographs, on the external camera, the wrist camera, or both, persistent or building up during the episode, and logs the image quality of every frame the policy receives. Evaluating six VLAs with the full LIBERO protocol in each condition, we find that a dirty lens costs every policy most of its success, that the two policies seeing only the external camera fail almost completely, and that policies with the same clean success differ by 57 points at the mildest raindrop level. \pifive{} and $\pi_0$ rely on the wrist camera, \pifive{} uses the external view as a backup so that its two views interact super-additively, and image quality predicts success only for the view a policy relies on. A restoration network matched to the contamination returns the frozen policies to near-clean success, but recovers nothing on a contaminant family held out of its training, does not transfer between rendered and photographed raindrops, and under the second renderer recovers raindrops only. Fine-tuning \pifive{} or $\pi_0$ on contaminated demonstrations recovers near-clean success with a single network, keeps part of its gain on a held-out family, and keeps most of it under the second renderer.
\end{abstract}

\IEEEpeerreviewmaketitle

\section{Introduction}
\label{sec:intro}
\begin{figure*}[t]
\centering
\includegraphics[width=\textwidth]{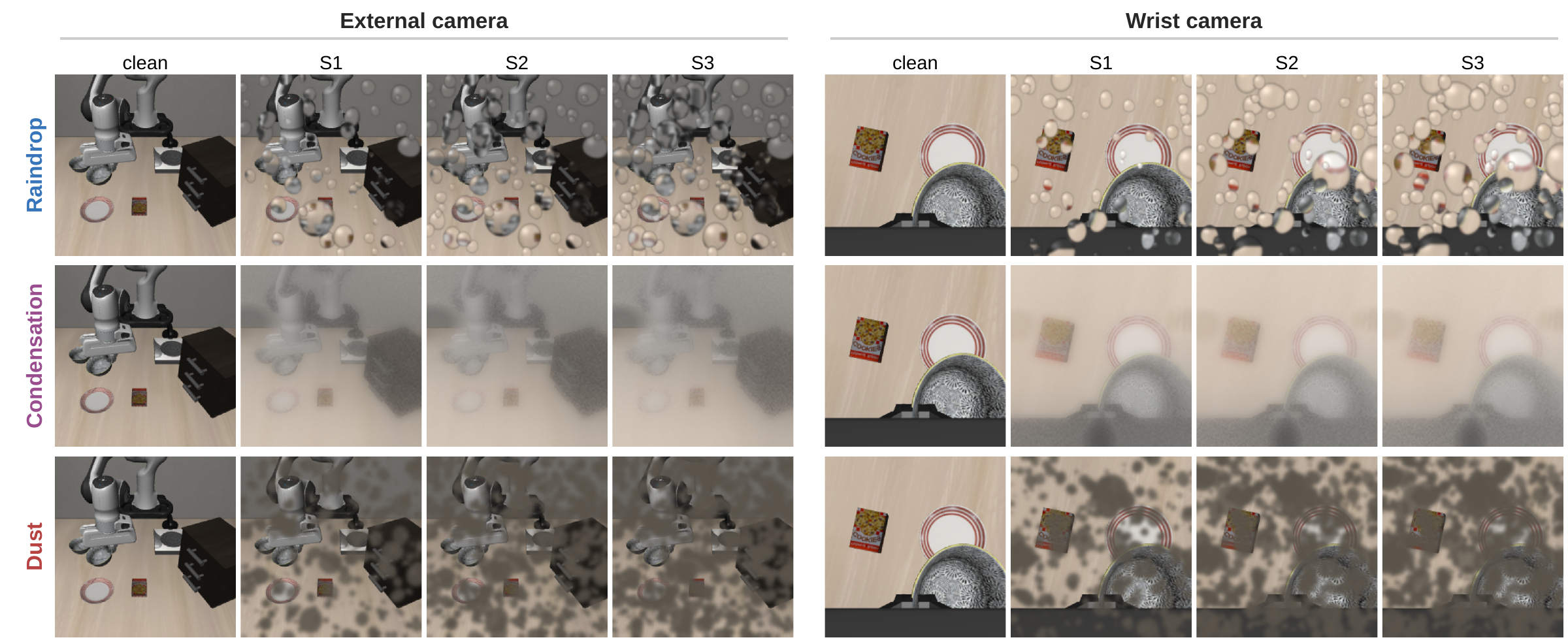}
\caption{\bench{} contamination on the external (left four columns) and wrist (right four columns) cameras of a LIBERO-Spatial scene: raindrops, condensation, and dust at severities S1--S3 of renderer B. Renderer A, used for all results except Sec.~\ref{sec:renderer}, is shown in Fig.~\ref{fig:teaser_a}.}
\label{fig:teaser}
\end{figure*}

Vision-language-action (VLA) models map camera images and a language instruction directly to robot actions~\cite{zitkovich2023rt,kim2024openvla,black2024pi_0,intelligence2025pi_}. On the LIBERO benchmark~\cite{liu2023libero}, recent fine-tuned VLAs succeed in more than 95\% of the episodes~\cite{kim2025fine,intelligence2025pi_}. These numbers are measured with a clean lens. A deployed robot looks through a lens or a protective window that collects water drops after cleaning or outdoor use, fogs over when it moves between temperatures, gathers dust, and picks up grease from fingers. Such contamination differs from the image corruptions studied so far~\cite{hendrycks2018benchmarking,chattopadhyay2021robustnav} in three ways. It is \emph{attached to the camera}: the degraded region stays fixed in the image while the scene moves behind it, and on a wrist camera it follows the gripper into every grasp. It is \emph{persistent}: every observation of the episode carries the same pattern, so a closed-loop policy cannot wait it out. It is \emph{camera-specific}: one view can be dirty while the other stays clean.

Robustness suites for VLAs perturb the scene layout, lighting, textures, distractors, language, viewpoint, initial state, and hardware setup~\cite{fei2025libero,zhou2025libero,cui2026libero,chen2026libero,guo2026robustness,wang2026liberox}. Their image-level perturbations are noise, blur, atmospheric fog, compression, and liquid splashes, applied to the frame rather than to one lens (Table~\ref{tab:compare}). \citet{orjuela2026improving} add water drops among other sensor corruptions and train a restoration network for \pifive{} and SmolVLA, but do not vary which camera is contaminated or test restoration on an unseen contaminant. None of these suites ties a persistent contaminant to one camera, so none can say which camera a policy needs clean, whether the other view compensates, or whether a restoration front end helps on contaminants it was not trained on.

We introduce \bench{}, a benchmark that adds lens contamination rendered from image-formation models to LIBERO while keeping its tasks, initial states, scene geometry, dynamics, and official success criterion (Fig.~\ref{fig:teaser}). \bench{} renders adherent raindrops, condensation (fog or grease films), and dust~\cite{gu2009removing,roser2009video,qian2018attentive} at three severities, plus a raindrop level matched to real photographs. Two separately implemented renderers provide their own S1--S3, so that the findings can be checked against the choice of rendering. Each camera carries its own layer, drawn from a seed shared by all policies, fixed in image coordinates for the whole episode or building up during it. Every frame the policy receives is logged with its PSNR and SSIM against the clean render.

We evaluate six VLAs with public LIBERO checkpoints, OpenVLA~\cite{kim2024openvla}, UniVLA~\cite{bu2025univla}, OpenVLA-OFT~\cite{kim2025fine}, $\pi_0$-FAST~\cite{pertsch2025fast}, $\pi_0$~\cite{black2024pi_0}, and \pifive{}~\cite{intelligence2025pi_}, with 2{,}000 episodes per condition, and organize the analysis around seven questions: how much success contamination costs (Sec.~\ref{sec:sweep}), which camera a policy needs clean (Sec.~\ref{sec:camera}), whether contamination that builds up during an episode costs less (Sec.~\ref{sec:dynamic}), whether a restoration front end recovers success (Sec.~\ref{sec:restore}), whether fine-tuning the policy on contaminated demonstrations does (Sec.~\ref{sec:finetune}), whether these results hold under a second renderer (Sec.~\ref{sec:renderer}), and whether image quality predicts success (Sec.~\ref{sec:iqa}). The answers expose weaknesses that clean benchmarks hide. Policies with the same clean success differ by up to 57 points at the mildest raindrop level, and the two policies that see only the external camera keep at most 2.8\% at the highest severity. \pifive{} and $\pi_0$ tolerate a dirty external camera but not a dirty wrist camera; for \pifive{} the two views interact super-additively, for $\pi_0$ they do not, and OpenVLA-OFT needs both views clean. A restoration network matched to the contamination returns the policies to near-clean success, yet recovers nothing on a contaminant family held out of its training, nor across the gap between rendered and photographed drops. Fine-tuning \pifive{} or $\pi_0$ on contaminated demonstrations recovers the same success with one network, transfers partly to a held-out family, and keeps 87--94\% under the layers of the second renderer, where the restoration network recovers raindrops but leaves condensation and dust near 60\%. Image quality predicts success only for the view the policy relies on.

Through this work, we provide:
\begin{enumerate}
\item \bench{}, a benchmark that attaches persistent or evolving contamination to one camera at a time under the official LIBERO protocol, with two separately implemented renderers, per-episode seeds, and per-frame image-quality logs.
\item A per-camera factorial evaluation that separates which camera a policy relies on and how the two views interact.
\item A comparison of two remedies, restoration front ends before the frozen policy and fine-tuning the policy on contaminated demonstrations, on trained, held-out, and photographed contaminants: restoration does not transfer across contaminant families or rendering domains, while fine-tuning transfers partly to a held-out family and largely to a second renderer.
\end{enumerate}

\section{Related Work}
\label{sec:related}

\textbf{VLA models and LIBERO.} VLAs fine-tune vision-language backbones to emit robot actions~\cite{zitkovich2023rt,kim2024openvla,team2024octo}. OpenVLA~\cite{kim2024openvla} predicts discretized actions from a single third-person image, and UniVLA~\cite{bu2025univla} plans in a task-centric latent action space learned from videos and decodes it to robot actions, also from the third-person image alone. OpenVLA-OFT~\cite{kim2025fine} adds parallel decoding, action chunking, a continuous action head, proprioception, and a wrist camera. $\pi_0$~\cite{black2024pi_0} attaches a flow-matching action expert to a vision-language model, $\pi_0$-FAST~\cite{pertsch2025fast} instead predicts compressed action tokens autoregressively, and \pifive{}~\cite{intelligence2025pi_} extends $\pi_0$ with co-training for open-world generalization. These four use an external and a wrist camera and report 85--97\% average success on the four LIBERO suites~\cite{liu2023libero}, which makes LIBERO a clean reference point for measuring degradation.

\begin{table}[t]
\centering
\caption{Visual perturbations in VLA robustness benchmarks on LIBERO. Lens: contaminants attached to the lens (drops, condensation, dust). Per cam.: visual perturbation varied per camera (external vs.\ wrist). Temporal: layers that persist and build up within an episode. Restore: restoration front end evaluated before a frozen policy. IQA: image quality of the frames the policy receives.}
\label{tab:compare}
\setlength{\tabcolsep}{2.4pt}
\begin{tabular}{l ccccc c}
\toprule
Benchmark & Lens & Per cam. & Temporal & Restore & IQA & VLAs \\
\midrule
LIBERO-PRO~\cite{zhou2025libero} & -- & -- & -- & -- & -- & 3 \\
LIBERO-Plus~\cite{fei2025libero} & -- & -- & -- & -- & -- & 10 \\
LIBERO-X~\cite{wang2026liberox} & -- & -- & -- & -- & -- & 5 \\
LIBERO-RIG~\cite{cui2026libero} & -- & \checkmark & -- & -- & -- & 9 \\
LIBERO-MOR~\cite{chen2026libero} & -- & -- & -- & -- & -- & 7 \\
\citet{guo2026robustness} & -- & -- & -- & -- & -- & 3 \\
\citet{orjuela2026improving} & drops & -- & -- & \checkmark & -- & 2 \\
\bench{} (ours) & \checkmark & \checkmark & \checkmark & \checkmark & \checkmark & 6 \\
\bottomrule
\end{tabular}
\end{table}

\textbf{Robustness benchmarks for VLAs.} Stress tests probe models under conditions their training did not cover, from common image corruptions~\cite{hendrycks2018benchmarking} to unseen malware types for graph neural networks~\cite{zhu2026stress}. LIBERO-PRO~\cite{zhou2025libero} perturbs objects, initial states, and instructions to separate memorization from task understanding, and LIBERO-X~\cite{wang2026liberox} varies object positions, scene topology, attributes, and language. LIBERO-Plus~\cite{fei2025libero} spans seven perturbation dimensions, among them camera viewpoint, lighting, background, and sensor noise in the form of blur and atmospheric fog, and masks the third-person view in an ablation. LIBERO-RIG~\cite{cui2026libero} varies the hardware setup, including the pose, field of view, and mount of each camera. LIBERO-MOR~\cite{chen2026libero} covers perturbations across the VLA pipeline, including noise, blur, compression, shadows, occlusion, and liquid splashes, and \citet{guo2026robustness} add multi-modal perturbations together with a robust training method. \citet{orjuela2026improving} show that sensor-level corruptions, among them water drops, drive \pifive{} and SmolVLA~\cite{shukor2025smolvla} from about 90\% to as low as 2\% success on LIBERO and train a restoration transformer that recovers most of it. In driving, DriveDegrade~\cite{que2026does} evaluates camera-only planners under mud splash, raindrops, and lens dirt. Table~\ref{tab:compare} summarizes how \bench{} differs: it targets contamination on the lens of a manipulation robot, with a per-episode layer that persists or builds up over time and differs between the external and wrist cameras, and it evaluates restoration on held-out contaminants.

\textbf{Modeling and removing lens contamination.} \citet{gu2009removing} model a dirty lens as a spatially varying attenuation plus a low-frequency scattering term. Adherent raindrops act as small convex lenses that show a minified, inverted, and defocused view of the scene~\cite{garg2007vision,roser2009video}, and raindrop images are commonly composed as a drop mask blending the background with the drop appearance~\cite{qian2018attentive}. Soiling detection on automotive cameras~\cite{uvrivcavr2019soilingnet,uvrivcavr2021let} and raindrop removal~\cite{qian2018attentive,jin2024raindrop,he2026lovif} and weather removal in videos~\cite{qian2026lovif} are studied as perception problems scored by image metrics. Restoration networks such as Restormer~\cite{zamir2022restormer}, NAFNet~\cite{chen2022simple}, and the all-weather Histoformer~\cite{sun2024restoring}, as well as all-in-one restoration methods~\cite{chen2026second}, are scored by PSNR and SSIM~\cite{wang2004image}, as are distortions that degrade recognition~\cite{dodge2016understanding}. \citet{sun2022rethinking} couple restoration to a downstream object detector and train it for detection accuracy. \bench{} scores them by the task success of a frozen policy that consumes their output.

\section{The \bench{} Benchmark}
\label{sec:bench}

\bench{} wraps the LIBERO simulator~\cite{liu2023libero,zhu2020robosuite} without touching its tasks, BDDL goal predicates, initial states, or physics. Each policy runs its official LIBERO evaluation script. The only change sits between the renderer and the policy: both $256{\times}256$ camera frames pass through a contamination layer after the $180^\circ$ flip that every LIBERO policy applies and before the policy's own resizing. Contamination is therefore expressed in the image orientation the policy sees, and the policy preprocessing stays exactly as released.

\subsection{Contamination models}
All contaminants live in lens coordinates. Let $I_0$ be the clean frame and $I$ the observed one.

All results use renderer A unless stated otherwise; renderer B, a second implementation, is described at the end of this subsection.

\textbf{Adherent raindrops} use the composition $I=(1-M)\odot I_0 + M\odot R$~\cite{qian2018attentive}. Renderer A places $n$ elliptical drops with radii drawn uniformly in $[r_{\min}, r_{\max}]$. Inside a drop, $R$ samples a point-inverted, minified view of the scene around and above it, as a convex water lens does~\cite{garg2007vision,roser2009video}; the drop image is Gaussian-blurred because the drop lies far outside the focal plane, and darkened towards the drop rim. The mask $M$ has soft edges.

\textbf{Condensation} is a field of micro-droplets that scatters light. A low-frequency density map $d$ with soft clear patches, raised to a floor density over the whole lens, sets a transmission $t = 1-d(1-t_{\min})$. The observed frame $I = t\,[(1-d)\,I_0 + d\,(G_\sigma * I_0)] + (1-t)\,A$ loses contrast and gains a forward-scattering glow under a light grey veil $A$. A grease or fingerprint film produces the same veiling and blur on a camera image, so this family covers both.

\textbf{Dust} follows the dirty-lens model of \citet{gu2009removing}, $I = I_0\odot a + b$. Elliptical clumps of dirt form an opacity map $o$, Gaussian-blurred because they lie far outside the focal plane; $a = 1-o$ and $b = 0.25\,o\,c$ is light scattered by the dirt with a brown tint $c$.

\textbf{Severity levels.} Each family has three severities (S1--S3), set by the drop number and radius, the fog density and $t_{\min}$, and the number and opacity of dirt clumps (App.~\ref{app:lens}). We calibrated these levels on \pifive{} with a pilot of 400 episodes per candidate level (all 40 tasks, the first 10 official initial states of the evaluation). The chosen S1 costs \pifive{} 7--12 points, S2 27--44 points, and S3 leaves it 20--32\% success. The other policies are evaluated at the same levels. We add one raindrop level that is set by the photographs instead of by a policy: the photo-matched level P uses 100 drops with radii in $[6,14]$\,px, the setting of a grid search over drop number and size whose rendered statistics are closest to the RainDrop medians.

\textbf{Renderer B.} A second renderer, implemented separately from renderer A, draws the three families with more of the detail seen in lens photographs (Fig.~\ref{fig:teaser}). Its raindrops have log-normal radii and slightly irregular outlines, are added until their union covers a fraction $\kappa$ of the lens, merge where they touch, image a wider field, and carry a thin dark rim from total internal reflection and a specular glint; the whole drop layer is defocused. Its condensation is denser towards the lens rim, has a fine droplet texture, and takes its veil $A$ from the scene's own low-frequency light, so that fog takes the tint of its surroundings. Its dust consists of many small particles with log-normal sizes and a few fibres whose transmissions multiply where they overlap, with $b = 0.6\,o\,c$ and a grey-brown tint. Its S1--S3 were calibrated on \pifive{} to the same targets as those of renderer A.

\textbf{Comparison with photographed raindrops.} We measured both renderers against the 307 test pairs of the RainDrop dataset~\cite{qian2018attentive}, photographed through a water-sprayed and a clean glass, segmenting drops in the same way in the photographs and in 200 rendered LIBERO frames (difference to the clean image at a 256\,px short side). Photographed drops cover a median 13.8\% of the frame (10th--90th percentile 2.4--51.9\%), with a median of 68 drops (23--208) and a median radius of 1.3\% of the frame height (0.7--3.5\%). Renderer A covers 10.4/15.9/23.7\% at S1/S2/S3 with 30--46 drops of median radius 1.8--2.0\%, and renderer B 10.9/20.0/27.9\% with 58--90 drops of median radius 1.5\%. Both renderers thus lie within the 10th--90th percentile of the photographs in coverage, drop count, and drop size; renderer B's drops are closer to the photographed ones in number and size.

\subsection{Temporal behaviour and camera assignment}
A contamination layer is drawn once per episode from a seed $h(\text{suite},\text{task},\text{trial})$, and each camera receives its own layer from that seed. Every policy therefore meets the same lens in the same episode. In \emph{persistent} mode the layer stays fixed for the whole episode, so it stays put in the image while the arm and the wrist camera move. In \emph{dynamic} mode the layer evolves with the control step $t$ over the suite's step budget $T$: raindrops and dust particles land at random times in the first 80\% of the episode and about a third of the drops slide downwards, while condensation thickens from 15--20\% to full strength by $0.6\,T$. The contamination advances with every simulator step, including steps executed open-loop from an action chunk.

The camera assignment is \emph{both}, \emph{external only}, or \emph{wrist only}. The core set has 19 conditions: clean; 3 families $\times$ 3 severities on both cameras; 3 families at S3 on the external camera only and on the wrist camera only; and 3 dynamic families at S3 on both cameras. Two blackout conditions replace one camera by a black frame. For the analysis of Sec.~\ref{sec:camera} we further give each camera its own severity, $i$ on the external and $j$ on the wrist camera with $i,j\in\{0,1,2,3\}$, which adds 30 conditions (46 per-camera combinations with clean). Three variants of the dynamic mode, the photo-matched level P, a layer redrawn on every frame, and the three families of renderer B at S1--S3 on both cameras complete the set.

\subsection{Protocol and metrics}
We follow the official LIBERO protocol of each policy: the four suites Spatial, Object, Goal, and Long (LIBERO-10), 10 tasks each, 50 trials per task from the official initial states, the official step budgets (220/280/300/520), and the official success predicate. The success predicate stays fixed across conditions, since the judgment rule alone can change the gaps measured between agents~\cite{wang2026same}. One condition is 2{,}000 episodes per policy. The primary metric is the average success rate (SR) over the four suites. For every policy query we also log PSNR and SSIM~\cite{wang2004image} of the observed (and restored) frame against the clean render of the same frame, which the simulator gives for free.

\subsection{Restoration front ends}
A restoration network can sit between the contamination layer and the policy and receive each contaminated camera frame. We test front ends with the policy checkpoint frozen. Histoformer~\cite{sun2024restoring} uses its official all-weather weights, trained on real raindrop, rain-fog, and snow photographs. NAFNet-LL is a NAFNet-width32~\cite{chen2022simple} trained by us on \bench{} contamination applied to the LIBERO demonstration frames that the policies were fine-tuned on (both cameras, every 10th frame, random family, severity, seed, and time step; 40k iterations with the PSNR loss of the official NAFNet recipe); it is matched to the contamination process by construction and serves as an upper reference for what a front end can recover. Three held-out variants train the same network on two families and leave out the third. NAFNet-RD trains the same network with the same recipe on the 861 training pairs of the RainDrop photographs~\cite{qian2018attentive}, so that it differs from NAFNet-LL only in whether its drops are rendered or photographed (App.~\ref{app:restore}).

\section{Experimental Setup}
\label{sec:setup}

\textbf{Policies.} We evaluate the released LIBERO checkpoints of six VLAs, each with its official evaluation code, preprocessing, and action execution (Table~\ref{tab:policies}; details in App.~\ref{app:models}). OpenVLA~\cite{kim2024openvla} and UniVLA~\cite{bu2025univla} use one checkpoint per suite and see only the external camera. OpenVLA-OFT~\cite{kim2025fine} uses the single checkpoint trained on all four suites with both cameras, proprioception, an L1 action head, and 8-step chunks executed open-loop. $\pi_0$-FAST~\cite{pertsch2025fast}, $\pi_0$~\cite{black2024pi_0}, and \pifive{}~\cite{intelligence2025pi_} run their openpi LIBERO checkpoints with both cameras and 10-step chunks of which 5 steps are executed, as in the official client.

\begin{table}[t]
\centering
\caption{Policies and reproduction of their clean LIBERO success (average over the four suites, 2{,}000 episodes) in our harness against the officially reported number.}
\label{tab:policies}
\setlength{\tabcolsep}{3pt}
\begin{tabular}{l l c cc}
\toprule
Policy & Cameras & Chunk & Official & Ours \\
\midrule
OpenVLA~\cite{kim2024openvla} & external & 1 & 76.5 & 75.0 \\
UniVLA~\cite{bu2025univla} & external & 1 & 95.2 & 94.5 \\
OpenVLA-OFT~\cite{kim2025fine} & ext.\,+\,wrist & 8 & 96.8 & 96.8 \\
$\pi_0$-FAST~\cite{pertsch2025fast} & ext.\,+\,wrist & 5 & 85.5 & 84.0 \\
$\pi_0$~\cite{black2024pi_0} & ext.\,+\,wrist & 5 & 94.15 & 92.5 \\
\pifive{}~\cite{intelligence2025pi_} & ext.\,+\,wrist & 5 & 96.85 & 96.8 \\
\bottomrule
\end{tabular}
\end{table}

\textbf{Reproduction.} Without contamination, all six policies reproduce their reported clean success within 1.7 points (Table~\ref{tab:policies}). For the restoration study we checked our Histoformer pipeline on the RainDrop test set~\cite{qian2018attentive} with the official weights and scoring script: 33.07\,dB / 0.9442 against 33.06\,dB / 0.9441 in the original paper~\cite{sun2024restoring}.

\textbf{Scale.} Every condition is evaluated with the full official protocol, 2{,}000 episodes per policy. \pifive{} is evaluated in all 83 conditions and front-end settings, OpenVLA-OFT and $\pi_0$ in the core set with blackout, restoration, the photo-matched and half-budget variants, the per-camera factorial, and renderer B, $\pi_0$-FAST in the clean condition, the nine both-camera conditions, and renderer B, OpenVLA in the clean condition and the nine both-camera conditions, and UniVLA in the clean condition and the three both-camera S3 conditions. The six fine-tuned models add 78 model--condition pairs. The study comprises 674{,}000 episodes, not counting the calibration pilots.

\section{How Much Does a Dirty Lens Cost?}
\label{sec:sweep}

\begin{table*}[t]
\centering
\caption{Average success rate (\%) over the four LIBERO suites with both cameras contaminated (persistent layers, 2{,}000 episodes per cell). Off.: officially reported clean success. Mean: average over the nine contaminated conditions. UniVLA is evaluated on the clean and S3 conditions (--). Bold: best policy per column.}
\label{tab:main}
\setlength{\tabcolsep}{4.5pt}
\begin{tabular}{l cc ccc ccc ccc c}
\toprule
 & \multicolumn{2}{c}{Clean} & \multicolumn{3}{c}{Raindrop} & \multicolumn{3}{c}{Condensation} & \multicolumn{3}{c}{Dust} & \\
\cmidrule(lr){2-3}\cmidrule(lr){4-6}\cmidrule(lr){7-9}\cmidrule(lr){10-12}
Policy & Off. & Ours & S1 & S2 & S3 & S1 & S2 & S3 & S1 & S2 & S3 & Mean \\
\midrule
OpenVLA & 76.5 & 75.0 & 9.0 & 2.4 & 0.2 & 13.1 & 1.5 & 0.1 & 15.5 & 2.2 & 0.1 & 4.9 \\
UniVLA & 95.2 & 94.5 & -- & -- & 0.7 & -- & -- & 0.2 & -- & -- & 2.8 & -- \\
OpenVLA-OFT & 96.8 & \textbf{96.8} & 29.6 & 10.0 & 1.5 & 62.6 & 35.2 & 18.2 & 66.8 & 37.1 & 9.0 & 30.0 \\
$\pi_0$-FAST & 85.5 & 84.0 & 59.6 & 42.0 & 21.4 & 70.4 & \textbf{54.1} & 26.8 & 67.4 & 39.3 & 4.4 & 42.8 \\
$\pi_0$ & 94.15 & 92.5 & 58.8 & 37.9 & 17.6 & 74.7 & 53.7 & \textbf{38.1} & 80.0 & 66.1 & \textbf{38.9} & 51.8 \\
\pifive{} & 96.85 & \textbf{96.8} & \textbf{86.7} & \textbf{65.5} & \textbf{29.0} & \textbf{84.9} & 53.1 & 20.0 & \textbf{90.2} & \textbf{70.2} & 32.1 & 59.0 \\
\bottomrule
\end{tabular}
\end{table*}

\begin{figure}[t]
\centering
\includegraphics[width=\columnwidth]{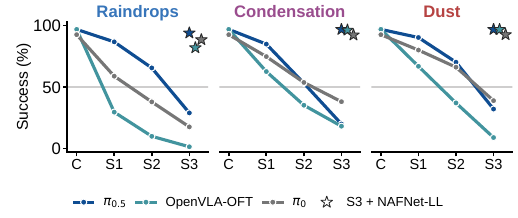}
\caption{Average success rate over the four LIBERO suites (2{,}000 episodes per point) with both cameras contaminated (persistent). C: clean. Stars: S3 with the NAFNet-LL front end.}
\label{fig:levels}
\end{figure}

Table~\ref{tab:main} and Fig.~\ref{fig:levels} report the severity sweep with both cameras contaminated.

\textbf{Finding 1: Lens contamination costs every policy most of its success, and the cost grows steeply with severity.} For \pifive{}, every family takes success from 85--90\% at S1 to 53--70\% at S2 and to 20--32\% at S3: raindrops 86.7/65.5/29.0\%, condensation 84.9/53.1/20.0\%, and dust 90.2/70.2/32.1\%. Condensation is the most harmful at S2 and S3. $\pi_0$ falls to 17.6--38.9\% at S3 and OpenVLA-OFT to 1.5--18.2\%. $\pi_0$-FAST keeps 59.6--70.4\% at S1 and 21.4\% (raindrop), 26.8\% (condensation), and 4.4\% (dust) at S3. OpenVLA and UniVLA, which see only the external camera, fail almost completely: OpenVLA keeps 9.0--15.5\% at S1 and at most 0.2\% at S3, and UniVLA keeps 0.2--2.8\% at S3. At the photo-matched raindrop level P, \pifive{} keeps 80.8\%, between its S1 and S2 results, and $\pi_0$ and OpenVLA-OFT keep 59.7 and 25.4\%. Contamination at the amount found in real photographs thus already removes a fifth of the success of the most robust policy.

\textbf{Finding 2: Clean success does not predict robustness.} OpenVLA-OFT and \pifive{} reach the same 96.8\% on a clean lens, yet at the mildest raindrop level OpenVLA-OFT keeps 29.6\% and \pifive{} 86.7\%. UniVLA reaches 94.5\% on a clean lens, 2.3 points below \pifive{}, and keeps at most 2.8\% at S3, where \pifive{} keeps 20.0--32.1\%. Averaged over the nine contaminated conditions, \pifive{} keeps 59.0\%, $\pi_0$ 51.8\%, $\pi_0$-FAST 42.8\%, OpenVLA-OFT 30.0\%, and OpenVLA 4.9\%. The ranking also depends on the contaminant: $\pi_0$, the weakest of the three two-camera policies on a clean lens, is the strongest under S3 condensation (38.1\%) and dust (38.9\%), while \pifive{} is strongest under raindrops at every level, and $\pi_0$-FAST is above \pifive{} under S3 condensation (26.8\%) but keeps only 4.4\% under S3 dust.

\textbf{Finding 3: Long-horizon tasks pay most for a dirty lens.} LIBERO-Long degrades first in every family and for every policy (\pifive{} condensation S2: 10.6\%, S3: 1.0\%), and LIBERO-Object holds best (\pifive{} dust S3: 51.2\%). A long task has more steps at which a degraded view can derail the policy, and its second subtask starts from a state the clean demonstrations rarely cover. The per-suite results for every condition are in App.~\ref{app:suites}.

\section{Which Camera Does a Policy Need Clean?}
\label{sec:camera}

\begin{figure}[t]
\centering
\includegraphics[width=\columnwidth]{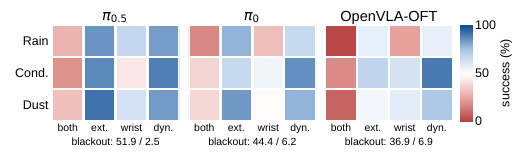}
\caption{Success rate at S3 by family (rows) and contaminated camera (columns): both cameras, external only, wrist only, and both building up during the episode (dyn.). Below each panel: success with the external / wrist view blacked out.}
\label{fig:camera}
\end{figure}

Fig.~\ref{fig:camera} contaminates one camera at a time and blacks out one camera entirely.

\textbf{Finding 4: \pifive{} and $\pi_0$ rely on the wrist camera; OpenVLA-OFT needs both.} With S3 contamination on the external camera alone, \pifive{} keeps 84.9--91.8\% success, close to clean, while the same contamination on the wrist camera alone costs 30--53 points (raindrop 67.0\%, condensation 43.5\%, dust 62.8\%). Blacking out the external view leaves 51.9\%; blacking out the wrist view leaves 2.5\%. A contaminated external view is thus tolerated while a missing one is not: \pifive{} still draws on a degraded external view. $\pi_0$ shows the same asymmetry (8--26 against 38--61 points; wrist blackout 6.2\%). OpenVLA-OFT has no such tolerance. S3 contamination on the external camera alone lowers it to 53.5--68.2\%, on the wrist camera alone to 24.1--62.4\%, and a blacked-out wrist view leaves 6.9\%. OpenVLA and UniVLA, without a wrist camera, have nothing to fall back on and fail at S3 (Finding~1).

\begin{figure}[t]
\centering
\includegraphics[width=\columnwidth]{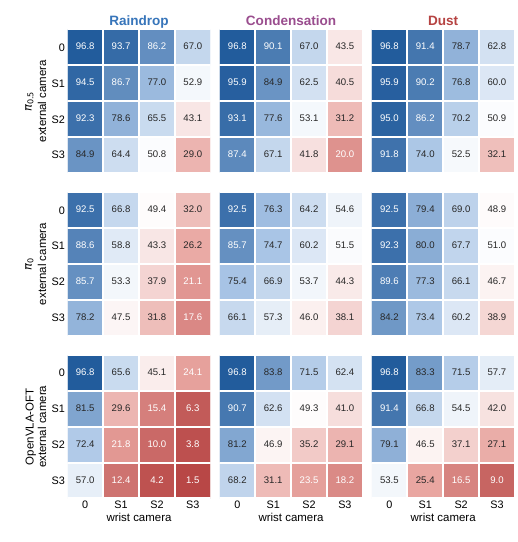}
\caption{Success rate (\%) of \pifive{} (top), $\pi_0$ (middle), and OpenVLA-OFT (bottom) with severity $i$ on the external camera (rows) and $j$ on the wrist camera (columns), persistent, 2{,}000 episodes per cell. The diagonal is the both-camera sweep of Table~\ref{tab:main}.}
\label{fig:factorial}
\end{figure}

\textbf{Finding 5: The wrist severity dominates for $\pi_0$ and \pifive{}, and the policies combine the two views differently.} To separate the two cameras over the whole severity range, we give each camera its own severity for \pifive{}, $\pi_0$, and OpenVLA-OFT (Fig.~\ref{fig:factorial}; 46 conditions with clean per policy, 2{,}000 episodes each). For \pifive{} and $\pi_0$, a given severity costs more on the wrist camera than on the external one in all 18 off-diagonal pairs, e.g.\ for \pifive{} raindrops at external S3 and wrist S1 leave 64.4\%, at external S1 and wrist S3 52.9\%. For \pifive{}, in all 27 cells with both cameras dirty, the loss exceeds the sum of the two single-camera losses, and the excess grows with the external severity (raindrops, wrist S3: 44.0 points lost at external S1 against a sum of 32.1, 67.8 against 41.7 at external S3). A dirty external view therefore costs \pifive{} little while the wrist view is clean and much once the wrist view degrades: the external view is the backup that carries the policy when the wrist view fails. $\pi_0$ has no such backup. Its losses add up for raindrops and dust (excess between $-2.3$ and $+6.7$ points) and stay 2.8--10.0 points below the sum for condensation, so once its wrist view degrades, a dirty external view costs it little more. OpenVLA-OFT loses more than the sum in 25 of the 27 cells, by up to 24 points; the two exceptions are raindrop cells where success is already below 4\%. Its asymmetry depends on the other view. With one camera clean, a dirty wrist view costs more (raindrop S1: 65.6\% on the wrist camera against 81.5\% on the external one), while with both cameras dirty under condensation and dust the external severity costs more (dust at external S3 and wrist S1: 25.4\%, at external S1 and wrist S3: 42.0\%). OpenVLA-OFT thus needs both views throughout (Finding~4), and each additional dirty view costs it more than it would alone.

\section{Does Contamination That Builds Up Cost Less?}
\label{sec:dynamic}

\textbf{Finding 6: Contamination that builds up during the episode costs less than contamination present from the first frame, mostly because the policy finishes early.} When the S3 layer builds up over the step budget, \pifive{} keeps 83.2\% (raindrop), 89.2\% (condensation), and 83.7\% (dust), against 29.0/20.0/32.1\% for persistent S3; $\pi_0$ and OpenVLA-OFT keep 66.4/86.2/78.3\% and 56.4/90.3/73.3\%. Successful episodes end well before the step budget (median 102--146 steps on the short suites and 252 on LIBERO-Long, against budgets of 220--520), so a schedule over the full budget leaves much of a successful episode lightly contaminated. Completing the layer within half the budget, so that it reaches full strength before a typical successful episode ends, lowers \pifive{} to 60.3/43.5/56.4\% ($\pi_0$: 47.2/56.6/61.1\%; OpenVLA-OFT: 21.6/45.1/36.6\%). Building up still costs less than a layer present from the first frame, consistent with the approach and grasp happening while the lens is still clear, but the gap shrinks to 24--31 points, and condensation, which forms over the whole lens, benefits least. Redrawing the S3 raindrop layer on every frame at the same coverage gives \pifive{} 31.5\% against 29.0\% persistent: seeing one frame at a time, the policy gains little from regions uncovered in other frames.

\section{Can Restoration Recover Success?}
\label{sec:restore}

\begin{table}[t]
\centering
\caption{Restoration front ends with the policy frozen (S3, both cameras). SR in \%; PSNR (dB) of the external view the policy receives, against the clean render. $^\dagger$Each column uses a NAFNet-LL trained without that column's family (held-out family); clean not evaluated. NAFNet-RD: the same network trained on RainDrop photographs, evaluated on raindrops.}
\label{tab:restore}
\setlength{\tabcolsep}{2.5pt}
\begin{tabular}{ll cccc}
\toprule
Policy & Front end & Clean & Rain & Cond. & Dust \\
\midrule
\pifive{} & none & 96.8 & 29.0\,/\,17.9 & 20.0\,/\,9.9 & 32.1\,/\,10.6 \\
 & Histoformer & 97.0\,/\,63.1 & 31.1\,/\,18.2 & 12.4\,/\,10.1 & 34.0\,/\,10.5 \\
 & NAFNet-RD & 96.5\,/\,36.6 & 30.7\,/\,18.2 &  &  \\
 & NAFNet-LL & 96.8\,/\,69.3 & 93.9\,/\,27.1 & 96.8\,/\,35.8 & 96.8\,/\,38.5 \\
 & NAFNet-LL$^\dagger$ &  & 25.3\,/\,18.3 & 19.4\,/\,9.9 & 35.3\,/\,11.6 \\
\midrule
OpenVLA-OFT & none & 96.8 & 1.5\,/\,17.8 & 18.2\,/\,9.9 & 9.0\,/\,10.6 \\
 & Histoformer & 96.9\,/\,63.2 & 1.5\,/\,18.1 & 10.6\,/\,10.0 & 9.8\,/\,10.5 \\
 & NAFNet-LL & 96.3\,/\,69.3 & 81.9\,/\,27.1 & 96.2\,/\,35.8 & 96.7\,/\,38.7 \\
 & NAFNet-LL$^\dagger$ &  & 1.2\,/\,18.2 & 17.1\,/\,9.9 & 7.3\,/\,11.6 \\
\midrule
$\pi_0$ & none & 92.5 & 17.6\,/\,17.8 & 38.1\,/\,9.9 & 38.9\,/\,10.6 \\
 & NAFNet-LL & 92.5\,/\,69.2 & 88.5\,/\,27.1 & 92.3\,/\,35.8 & 92.6\,/\,38.5 \\
\bottomrule
\end{tabular}
\end{table}

Table~\ref{tab:restore} places a restoration front end before the frozen policy on both cameras, in every episode including clean ones. No front end costs success on clean inputs (\pifive{} 96.5--97.0\%, OpenVLA-OFT 96.3--96.9\%, $\pi_0$ 92.5\%).

\textbf{Finding 7: A front end matched to the contamination returns the frozen policies to near-clean success.} NAFNet-LL, trained on the same contamination process, recovers most of the loss: \pifive{} reaches 93.9/96.8/96.8\% at S3 (raindrop/condensation/dust), OpenVLA-OFT 81.9/96.2/96.7\%, and $\pi_0$ 88.5/92.3/92.6\%, from 29.0/20.0/32.1\%, 1.5/18.2/9.0\%, and 17.6/38.1/38.9\% without it. The remaining gap sits in raindrops on LIBERO-Long (85.0\% for \pifive{}, 64.0\% for OpenVLA-OFT), where drops hide parts of the scene that the network must fill in. The degradation of Sec.~\ref{sec:sweep} is therefore a perception failure that leaves the policy's control intact once the image is restored.

\textbf{Finding 8: Recovery does not transfer to a contaminant family held out of training.} We hold out each family in turn, training the same NAFNet on the other two (Table~\ref{tab:restore}, $\dagger$). For \pifive{}, each held-out family stays near its unrestored level: raindrops 25.3\% (29.0\% without a front end), condensation 19.4\% (20.0\%), and dust 35.3\% (32.1\%), while the model trained without condensation restores the two families it was trained on (95.3\% and 97.0\%). OpenVLA-OFT behaves the same way (1.2/17.1/7.3\% against 1.5/18.2/9.0\% without a front end). The all-weather Histoformer, trained on real weather photographs, recovers almost nothing: \pifive{} gains 2.1 and 1.9 points for raindrops and dust and loses 7.6 points under condensation (12.4\%).

\begin{table}[t]
\centering
\caption{PSNR (dB) of real and rendered raindrop images before and after each front end, against the clean pair. Real: the 307 RainDrop test pairs~\cite{qian2018attentive} at a 256\,px short side. Rendered: \bench{} raindrops on 200 LIBERO demonstration frames (both cameras). NAFNet-LL and NAFNet-RD share the architecture and training recipe and differ only in their training images (rendered layers on LIBERO frames vs.\ 861 RainDrop training photographs).}
\label{tab:restore_iqa}
\setlength{\tabcolsep}{4pt}
\begin{tabular}{l c cccc}
\toprule
Front end & Real & S1 & S2 & S3 & P \\
\midrule
none (input) & 23.5 & 21.5 & 19.6 & 17.6 & 20.5 \\
NAFNet-LL & 22.7 & \textbf{31.8} & \textbf{29.4} & \textbf{26.9} & \textbf{29.8} \\
NAFNet-RD & \textbf{28.4} & 22.8 & 20.5 & 18.2 & 21.4 \\
Histoformer & 27.5 & 22.0 & 19.9 & 17.9 & 20.7 \\
\bottomrule
\end{tabular}
\end{table}

\textbf{Finding 9: Recovery does not transfer between rendered and photographed drops either.} Histoformer's failure on raindrops could come from a missing family or from the appearance gap between rendered and photographed drops. To separate the two, NAFNet-RD trains the same network with the same recipe on the 861 RainDrop training photographs. Each network restores only images from its own training domain (Table~\ref{tab:restore_iqa}): NAFNet-RD gains 5.0\,dB on the real test photographs but only 0.5--1.3\,dB on rendered drops, NAFNet-LL gains 9.2--10.3\,dB on rendered drops and loses 0.7\,dB on the photographs, and Histoformer behaves like NAFNet-RD. Resolution is not the cause: all images are compared at a 256\,px short side. In closed loop, NAFNet-RD leaves \pifive{} at 30.7\% on raindrop S3 (29.0\% without a front end, 93.9\% with NAFNet-LL). Raindrops are thus not one domain for a restoration network: a front end recovers success when its training images match the drops the camera sees, and the gap between rendered and photographed drops is as large for restoration as a change of contaminant family. A deployed front end therefore needs training data from the contaminants and the camera it will face.

\section{Does Fine-Tuning on Contaminated Data Recover Success?}
\label{sec:finetune}

\begin{table*}[t]
\centering
\caption{\pifive{} and $\pi_0$ fine-tuned on contaminated demonstrations against the released checkpoints, \pifive{} also with the NAFNet-LL front end. $p_{\text{clean}}$: probability of a clean training sample (0.2 unless stated). Average success rate (\%) over the four suites, both cameras contaminated. Grey: the family held out of fine-tuning. --: not evaluated.}
\label{tab:finetune}
\setlength{\tabcolsep}{4.5pt}
\begin{tabular}{l c ccc ccc ccc}
\toprule
 & & \multicolumn{3}{c}{Raindrop} & \multicolumn{3}{c}{Condensation} & \multicolumn{3}{c}{Dust} \\
\cmidrule(lr){3-5}\cmidrule(lr){6-8}\cmidrule(lr){9-11}
Model & Clean & S1 & S2 & S3 & S1 & S2 & S3 & S1 & S2 & S3 \\
\midrule
\pifive{} (released) & 96.8 & 86.7 & 65.5 & 29.0 & 84.9 & 53.1 & 20.0 & 90.2 & 70.2 & 32.1 \\
\quad + NAFNet-LL front end & 96.8 & -- & -- & 93.9 & -- & -- & 96.8 & -- & -- & 96.8 \\
Fine-tuned, all families & 95.6 & 95.4 & 94.8 & 92.7 & 96.6 & 96.2 & 96.2 & 97.0 & 97.4 & 97.0 \\
\midrule
Fine-tuned, w/o raindrop & 97.5 & \cellcolor{black!10}90.4 & \cellcolor{black!10}77.3 & \cellcolor{black!10}43.4 & -- & -- & 96.7 & -- & -- & 96.4 \\
Fine-tuned, w/o condensation & 97.1 & -- & -- & 92.6 & \cellcolor{black!10}93.1 & \cellcolor{black!10}78.0 & \cellcolor{black!10}45.9 & -- & -- & 96.4 \\
Fine-tuned, w/o dust & 96.5 & -- & -- & 93.9 & -- & -- & 96.3 & \cellcolor{black!10}96.1 & \cellcolor{black!10}93.9 & \cellcolor{black!10}89.3 \\
\midrule
Fine-tuned, all families, $p_{\text{clean}}=0.5$ & 92.7 & 91.6 & 89.6 & 84.4 & 92.5 & 94.4 & 93.8 & 95.2 & 94.7 & 95.6 \\
\midrule
$\pi_0$ (released) & 92.5 & 58.8 & 37.9 & 17.6 & 74.7 & 53.7 & 38.1 & 80.0 & 66.1 & 38.9 \\
$\pi_0$ fine-tuned, all families & 93.0 & 92.5 & 91.6 & 89.5 & 92.6 & 93.8 & 93.0 & 93.3 & 92.6 & 92.3 \\
\bottomrule
\end{tabular}
\end{table*}

Instead of placing a front end before the frozen policy, the policy itself can learn from contaminated images. We continue training the released \pifive{} LIBERO checkpoint for 10{,}000 steps on the same LIBERO demonstrations, contaminating each training sample with probability 0.8 with a random family, severity S1--S3, and camera assignment (both, external, or wrist), from layer seeds disjoint from the evaluation seeds (App.~\ref{app:ft}). Three held-out variants each exclude one family from fine-tuning, as for NAFNet. We further train \pifive{} with clean samples at probability 0.5 instead of 0.2, and $\pi_0$ with the original recipe (Table~\ref{tab:finetune}).

\textbf{Finding 10: Fine-tuning on contaminated demonstrations removes the cost of a dirty lens, with one network and little loss on a clean lens.} The fine-tuned \pifive{} keeps 92.7--97.4\% under every family and severity with both cameras contaminated, and 94.0--96.5\% with one camera contaminated at S3, where the released checkpoint keeps 20.0--90.2\% and 43.5--91.8\%. On a clean lens it reaches 95.6\% (released: 96.8\%). At S3 it matches the released checkpoint with the NAFNet-LL front end (92.7/96.2/97.0\% against 93.9/96.8/96.8\% for raindrop/condensation/dust) without a second network at inference. Its weakest cell is again raindrops on LIBERO-Long (85.0\%).

\textbf{Finding 11: Fine-tuning transfers partly to a held-out family, where restoration transfers nothing.} With a family held out of fine-tuning, \pifive{} keeps 43.4\% under S3 raindrops, 45.9\% under S3 condensation, and 89.3\% under S3 dust, against 29.0/20.0/32.1\% for the released checkpoint and 25.3/19.4/35.3\% with the NAFNet that held out the same family. At S1 the held-out models keep 90.4/93.1/96.1\%, above the released checkpoint (86.7/84.9/90.2\%). Each held-out model keeps 92.6--96.8\% on the two families it was trained on and 96.5--97.5\% on a clean lens. Training the policy on some contaminants therefore makes it more tolerant of others, most of all for dust, but raindrops and condensation at S3 still cost it more than half of its success when they are missing from training. As with restoration, a deployed policy needs training data from the contaminants its cameras will face.

\textbf{Finding 12: Fine-tuning works the same way for $\pi_0$, and more clean samples in training do not help.} $\pi_0$ fine-tuned with the same recipe keeps 89.5--93.8\% under every family and severity, where the released $\pi_0$ keeps 17.6--80.0\%, and 93.0\% on a clean lens (released: 92.5\%). \pifive{} trained with half of its samples clean keeps 84.4--95.6\% under contamination and 92.7\% on a clean lens, below the recipe with 80\% contaminated samples in all ten columns of Table~\ref{tab:finetune}, most of all under S3 raindrops (84.4 against 92.7\%). A larger share of clean samples thus protects neither clean success nor robustness at a fixed number of training steps.

\section{Do the Results Hold under a Second Renderer?}
\label{sec:renderer}

\begin{table*}[t]
\centering
\caption{Success rate (\%) with both cameras contaminated by the layers of renderer A (S3, as in Table~\ref{tab:main}) and of renderer B (S1--S3, Sec.~\ref{sec:bench}). The NAFNet-LL front end and all fine-tuned models were trained on renderer-A layers only. Grey: the family held out of fine-tuning. --: not evaluated.}
\label{tab:renderer}
\setlength{\tabcolsep}{3.5pt}
\begin{tabular}{l cccc cccc cccc}
\toprule
 & \multicolumn{4}{c}{Raindrop} & \multicolumn{4}{c}{Condensation} & \multicolumn{4}{c}{Dust} \\
\cmidrule(lr){2-5}\cmidrule(lr){6-9}\cmidrule(lr){10-13}
Policy & A S3 & B S1 & B S2 & B S3 & A S3 & B S1 & B S2 & B S3 & A S3 & B S1 & B S2 & B S3 \\
\midrule
OpenVLA & 0.2 & -- & -- & -- & 0.1 & -- & -- & -- & 0.1 & -- & -- & -- \\
UniVLA & 0.7 & -- & -- & -- & 0.2 & -- & -- & -- & 2.8 & -- & -- & -- \\
OpenVLA-OFT & 1.5 & 40.2 & 10.3 & 1.6 & 18.2 & 72.7 & 45.7 & 25.2 & 9.0 & 73.1 & 32.1 & 15.9 \\
$\pi_0$-FAST & 21.4 & 58.7 & 36.7 & 18.1 & 26.8 & 72.7 & 59.8 & 39.2 & 4.4 & 68.0 & 33.7 & 14.5 \\
$\pi_0$ & 17.6 & 60.3 & 32.5 & 16.4 & 38.1 & 83.0 & 71.0 & 50.1 & 38.9 & 79.0 & 55.9 & 44.1 \\
\pifive{} & 29.0 & 87.2 & 61.0 & 29.2 & 20.0 & 91.3 & 62.1 & 25.6 & 32.1 & 87.1 & 54.2 & 33.6 \\
\midrule
\pifive{} + NAFNet-LL & 93.9 & -- & -- & 92.0 & 96.8 & -- & -- & 60.0 & 96.8 & -- & -- & 58.7 \\
\pifive{} fine-tuned, all & 92.7 & 96.0 & 93.5 & 92.2 & 96.2 & 96.2 & 93.8 & 87.2 & 97.0 & 95.4 & 94.9 & 94.0 \\
\quad w/o raindrop & \cellcolor{black!10}43.4 & \cellcolor{black!10}-- & \cellcolor{black!10}-- & \cellcolor{black!10}54.3 & 96.7 & -- & -- & 82.8 & 96.4 & -- & -- & 94.2 \\
\quad w/o condensation & 92.6 & -- & -- & 92.6 & \cellcolor{black!10}45.9 & \cellcolor{black!10}-- & \cellcolor{black!10}-- & \cellcolor{black!10}58.5 & 96.4 & -- & -- & 94.4 \\
\quad w/o dust & 93.9 & -- & -- & 93.1 & 96.3 & -- & -- & 87.2 & \cellcolor{black!10}89.3 & \cellcolor{black!10}-- & \cellcolor{black!10}-- & \cellcolor{black!10}84.9 \\
\quad $p_{\text{clean}}=0.5$ & 84.4 & -- & -- & 92.4 & 93.8 & -- & -- & 87.4 & 95.6 & -- & -- & 93.9 \\
$\pi_0$ fine-tuned, all & 89.5 & -- & -- & 89.7 & 93.0 & -- & -- & 89.5 & 92.3 & -- & -- & 91.4 \\
\bottomrule
\end{tabular}
\end{table*}

All results so far use renderer A. Renderer B (Sec.~\ref{sec:bench}) draws the same three families with a separately implemented and more detailed layer model, and its S1--S3 were calibrated on \pifive{} to the same targets. We evaluate the four policies with a wrist camera at all nine renderer-B levels with both cameras contaminated, and \pifive{} with the NAFNet-LL front end and all fine-tuned models at S3 (Table~\ref{tab:renderer}). Neither NAFNet-LL nor any fine-tuned model saw renderer-B layers in training.

\textbf{Finding 13: The policy comparison carries over to the second renderer.} \pifive{} keeps 87.2/61.0/29.2\% (raindrop), 91.3/62.1/25.6\% (condensation), and 87.1/54.2/33.6\% (dust) at renderer-B S1--S3, within 6.4 points of renderer A at S1 and S3 and 4.5--16.0 points apart at S2. This agreement follows from the shared calibration targets; the other policies were not calibrated. Of the 54 pairwise comparisons among \pifive{}, $\pi_0$, $\pi_0$-FAST, and OpenVLA-OFT over the nine levels, 49 have the same order under both renderers, and the five that change are pairs within 4.0 points of each other under renderer A. $\pi_0$ is again the strongest policy under condensation and dust at S3 (50.1 and 44.1\%) and below \pifive{} under raindrops (16.4\%), and OpenVLA-OFT is again the weakest under raindrops at every level (40.2/10.3/1.6\%).

\textbf{Finding 14: Fine-tuning carries over to the second renderer; restoration carries over only for raindrops.} The NAFNet-LL front end, trained on renderer-A layers, returns \pifive{} to 92.0\% under renderer-B raindrops but only to 60.0\% under condensation and 58.7\% under dust, against 96.8\% for both under renderer A. The \pifive{} fine-tuned on renderer-A layers keeps 92.2/87.2/94.0\% under renderer-B S3 and 93.5--96.2\% at S1 and S2, and the fine-tuned $\pi_0$ keeps 89.7/89.5/91.4\%, against 16.4/50.1/44.1\% for the released $\pi_0$. A held-out family stays partly covered under renderer B as well (54.3/58.5/84.9\% against 29.2/25.6/33.6\% for the released \pifive{}). The restoration network learns to invert one rendering of fog and dirt and does not invert another, whereas the policy, trained to act from contaminated images rather than to undo them, tolerates the change of rendering. Together with Findings 8, 9, and 11, this places fine-tuning ahead of restoration whenever the contaminants at test time differ from those in the training data.

\section{Does Image Quality Predict Success?}
\label{sec:iqa}

\begin{figure}[t]
\centering
\includegraphics[width=\columnwidth]{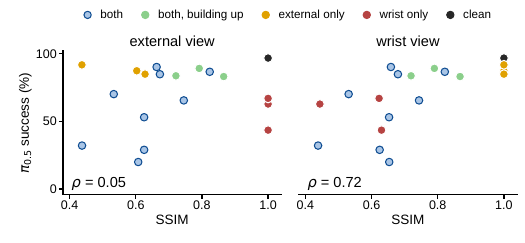}
\caption{\pifive{} success rate against the SSIM of the external (left) and wrist (right) view it receives, one point per condition; colour: contaminated camera(s). $\rho$: Spearman rank correlation over the 19 core conditions.}
\label{fig:ssim_sr}
\end{figure}

\textbf{Finding 15: Image quality predicts success only for the view the policy relies on.} Fig.~\ref{fig:ssim_sr} plots each condition's success rate against the SSIM of each view the policy receives. Over the 19 core conditions, \pifive{} success follows the wrist view (Spearman 0.72) and not the external view (0.05): contaminating only the external view lowers its SSIM to 0.44--0.63 at 85--92\% success, while contaminating only the wrist view leaves the external SSIM at 1.00 and success at 43.5--67.0\%. At S3 the external SSIM even ranks the families in reverse: dust lowers it most (0.44) yet leaves the highest success (32.1\%), while condensation lowers it less (0.61) and leaves the lowest (20.0\%). The per-camera factorial of Sec.~\ref{sec:camera} varies the two SSIMs independently. Over its 46 conditions, \pifive{} success follows the wrist SSIM (Spearman 0.73; 0.74 with the external SSIM partialled out) much more than the external SSIM (0.22; 0.29 partialled), and a linear fit of success on the SSIM loss of both views weights the wrist view 2.7 times as much as the external one. The small independent effect of the external view is the interaction of Finding~5. OpenVLA-OFT, which needs both views, correlates weakly with either (0.32 and 0.42), and combining the views (mean or product of SSIM) raises this only to 0.44--0.49. Restored inputs follow the same pattern: Histoformer barely changes the wrist view (SSIM 0.43--0.65 before and after), while NAFNet-LL raises its SSIM to 0.89--0.97 and its PSNR from 10.1--17.8 to 27.1--35.9\,dB, and success with it. An image metric is thus a useful proxy for control only when it is measured on the view the policy relies on, and a benchmark that scores restoration by PSNR or SSIM alone cannot tell which view that is.

\section{Conclusion}
\label{sec:conclusion}
\bench{} adds seeded, lens-attached, camera-specific contamination to LIBERO under the official protocol of each policy. A dirty lens costs every evaluated VLA most of its success, the two policies that see only the external camera fail almost completely, and policies with the same clean success differ by more than half of it at the same lens. \pifive{} and $\pi_0$ rely on the wrist camera, \pifive{} uses the external view as a backup so that its two views interact super-additively, OpenVLA-OFT needs both views, and image quality predicts success only for the view the policy relies on. A restoration front end matched to the contamination restores near-clean success with the policies frozen, which shows that the failure lies in perception, yet the recovery does not carry over to a held-out contaminant family or from photographed to rendered drops. Fine-tuning the policy on contaminated demonstrations recovers the same success without a front end, transfers partly to a held-out family, and keeps most of its gain under a second, separately implemented renderer, under which the restoration front end recovers only raindrops. Robustness to a dirty lens is therefore a property of the pair formed by the policy's camera reliance and the contaminants its perception was trained on, and \bench{} makes both measurable. The benchmark code, contamination seeds, and evaluation logs are released.

\textbf{Limitations and future work.} \bench{} renders contamination as an image-space layer over a simulator, so its drops and particles follow image-formation models of lens contamination~\cite{gu2009removing,qian2018attentive} and carry no refraction of true scene depth. Finding~9 shows that rendered and photographed drops differ in appearance for a restoration network; we plan to measure how the findings carry over to real contaminants on a physical arm with an external and a wrist camera, running the DROID~\cite{khazatsky2024droid} checkpoint of \pifive{}. Severities were calibrated on \pifive{}, and the other policies are compared at the same levels. UniVLA was evaluated on the clean and S3 conditions, and OpenVLA and UniVLA under renderer A only. Dynamic layers grow over a fixed schedule, so successful episodes, which end earlier, see less of them; the half-budget variant bounds this effect. Success rates come from a single evaluation seed per condition with 2{,}000 episodes each. Fine-tuning used a single schedule of 10{,}000 steps for every model.

\bibliographystyle{IEEEtranN}
\bibliography{ctl,main}

\clearpage
\appendices

\section{Contamination Parameters}
\label{app:lens}
\begin{figure*}[t]
\centering
\includegraphics[width=\textwidth]{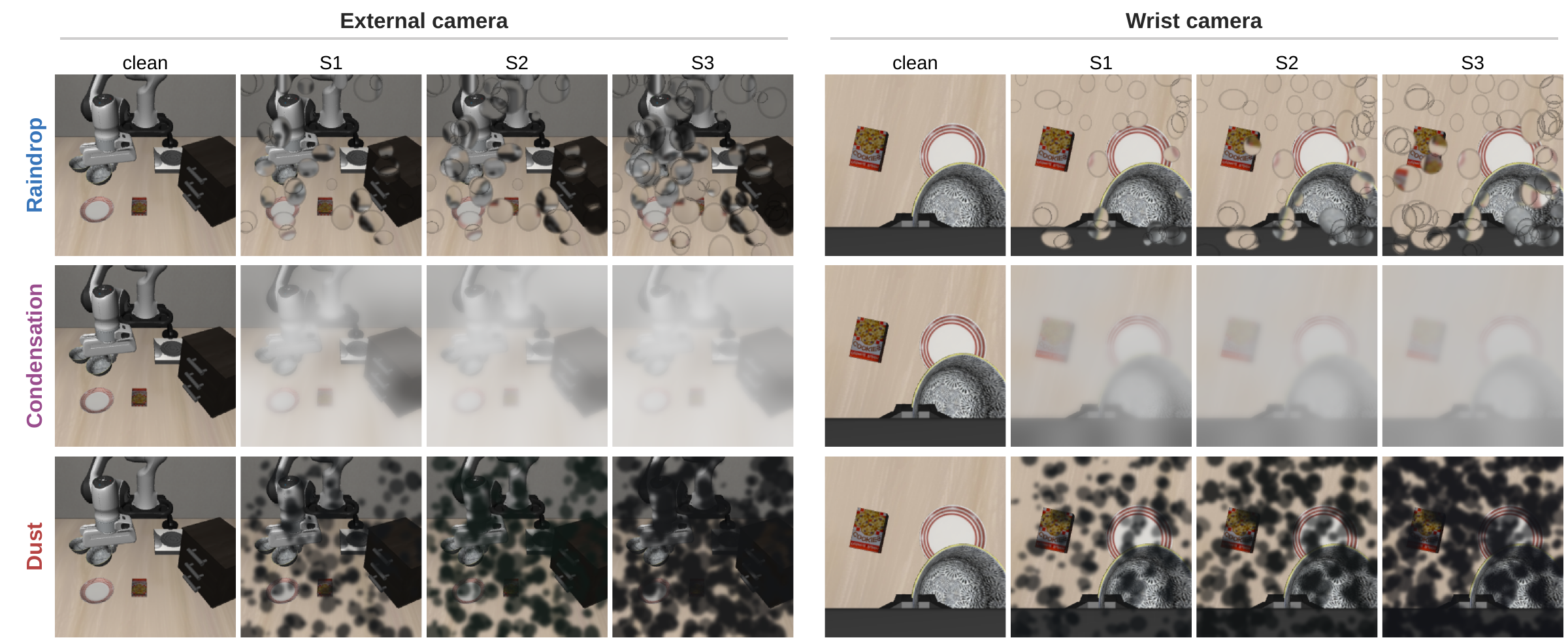}
\caption{Renderer A, used for all results except Sec.~\ref{sec:renderer}, on the scene of Fig.~\ref{fig:teaser}: raindrops, condensation, and dust at S1--S3 on the external (left) and wrist (right) cameras.}
\label{fig:teaser_a}
\end{figure*}

Table~\ref{tab:lensparams} lists the parameters of each family and severity for both renderers, and Fig.~\ref{fig:teaser_a} shows renderer A. Frames are $256{\times}256$; radii are in pixels. Renderer A raindrops: $n$ drops with radii drawn uniformly in $[r_{\min}, r_{\max}]$, which may overlap. Condensation: $t_{\min}$ is the minimum transmission, coverage the fraction of the lens on which the density field is non-zero, and the floor the density applied to the whole lens below the field. Dust: $n$ clumps with radii in $[r_{\min}, r_{\max}]$ and peak opacity $a$. Renderer B raindrops: drops with log-normal radii (median $\tilde r$, log-standard deviation 0.45) are added until their union covers the fraction $\kappa$ of the lens. Renderer B condensation: mean density $\bar d$ and minimum transmission $t_{\min}$. Renderer B dust: $n$ particles with log-normal radii (median 4.5\,px) and opacity 0.95, plus $\lfloor n/60\rfloor$ fibres. Each episode seeds the layer with a hash of suite, task, and trial, so all policies see the same layer in the same episode, and the external and wrist cameras receive independent layers from that seed.

\begin{table}[h]
\centering
\caption{Contamination parameters per renderer, family, and severity.}
\label{tab:lensparams}
\setlength{\tabcolsep}{4pt}
\begin{tabular}{l l l}
\toprule
Family & Level & Parameters \\
\midrule
\multicolumn{3}{l}{\emph{Renderer A}} \\
Raindrop & S1 & $n=30$, $r\in[8,20]$ \\
 & S2 & $n=40$, $r\in[8,22]$ \\
 & S3 & $n=58$, $r\in[9,23]$ \\
 & P & $n=100$, $r\in[6,14]$ \\
\midrule
Condensation & S1 & $t_{\min}=0.20$, coverage 0.95, floor 0.45 \\
 & S2 & $t_{\min}=0.15$, coverage 0.95, floor 0.65 \\
 & S3 & $t_{\min}=0.12$, coverage 1.00, floor 0.70 \\
\midrule
Dust & S1 & $n=170$, $r\in[3,12]$, $a=0.80$ \\
 & S2 & $n=240$, $r\in[4,13]$, $a=0.85$ \\
 & S3 & $n=340$, $r\in[4,14]$, $a=0.89$ \\
\midrule
\multicolumn{3}{l}{\emph{Renderer B}} \\
Raindrop & S1 & $\kappa=0.25$, $\tilde r=8.2$ \\
 & S2 & $\kappa=0.42$, $\tilde r=9.2$ \\
 & S3 & $\kappa=0.54$, $\tilde r=10.0$ \\
\midrule
Condensation & S1 & $\bar d=0.82$, $t_{\min}=0.27$ \\
 & S2 & $\bar d=0.865$, $t_{\min}=0.20$ \\
 & S3 & $\bar d=0.90$, $t_{\min}=0.16$ \\
\midrule
Dust & S1 & $n=310$ \\
 & S2 & $n=620$ \\
 & S3 & $n=760$ \\
\bottomrule
\end{tabular}
\end{table}

\textbf{Dynamic modes.} In the dynamic mode, raindrops and dust particles land at uniformly drawn times in the first 80\% of the schedule and about a third of the drops slide downwards; condensation thickens from 15--20\% to full density by 60\% of the schedule. The schedule spans the suite's step budget $T$ (\texttt{dyn}) or $T/2$ (\texttt{dynh}). In the redrawn mode (\texttt{rf}), a new persistent-mode layer with the same parameters is drawn at every control step.

\textbf{Severity calibration.} Candidate levels were evaluated on \pifive{} with 400 episodes each (all 40 tasks, the first 10 official initial states), and the chosen S1, S2, and S3 cost \pifive{} 7--12 points, 27--44 points, and leave 20--32\% success. The photo-matched level P was chosen by a grid search over drop number $n\in\{40,55,70,85,100,120\}$ and five radius ranges from $[3,8]$ to $[8,20]$, minimizing the distance of the median coverage, drop count, and equivalent radius of 200 rendered frames to those of the 307 RainDrop test photographs~\cite{qian2018attentive}, measured with the same drop segmentation. Renderer B's S1--S3 were chosen in the same way from its own candidate ladders (8 raindrop, 5 condensation, and 9 dust candidates, 400 episodes each), for the same three bands of \pifive{} success: in the pilot, the chosen S1 costs \pifive{} 5--10 points, S2 34--42 points, and S3 leaves it 27--35\% success.

\section{Policy Details}
\label{app:models}
\textbf{OpenVLA}~\cite{kim2024openvla} (7B, Prismatic backbone with DINOv2 and SigLIP encoders, Llama~2 language model) predicts one 7-dimensional action per step as discretized tokens from the $224{\times}224$ external image and the instruction. We use the four per-suite fine-tuned LIBERO checkpoints released with OpenVLA and the official evaluation script, which centre-crops the image.

\textbf{UniVLA}~\cite{bu2025univla} (7B, Prismatic backbone) predicts task-centric latent action tokens from the $224{\times}224$ external image, the instruction, and the latent actions of the previous step, and a light action decoder maps them, with the visual embedding, to robot actions that are temporally ensembled over a 12-step window. We use the four per-suite LIBERO checkpoints and the official evaluation script, including its per-suite step budgets; the model and the action decoder run in a separate process from the simulator, which does not change the computation.

\textbf{OpenVLA-OFT}~\cite{kim2025fine} replaces autoregressive decoding by parallel decoding of an 8-step action chunk with an L1 regression head, and adds the wrist image and proprioception as inputs. We use the released checkpoint trained on all four suites together and execute each chunk open-loop as in the official script.

\textbf{$\pi_0$}~\cite{black2024pi_0} attaches a 300M flow-matching action expert to the PaliGemma vision-language model and denoises a 10-step action chunk in 10 integration steps from the external and wrist images and the robot state. \textbf{\pifive{}}~\cite{intelligence2025pi_} uses the same architecture, co-trained on heterogeneous robot and web data. $\pi_0$-FAST~\cite{pertsch2025fast} uses the PaliGemma backbone to predict the action chunk autoregressively as FAST tokens, a DCT-based compression of the chunk. We use the openpi checkpoints \texttt{pi0\_fast\_libero}, \texttt{pi0\_libero}, and \texttt{pi05\_libero} through the official policy server and LIBERO client, executing 5 of the 10 predicted steps before replanning.

Contamination is applied to the $256{\times}256$ frames after the $180^\circ$ rotation that all six evaluation scripts apply, and before each policy's own resizing and normalization. The front ends operate at the same point.

\section{Restoration Front Ends and Image Quality}
\label{app:restore}
\textbf{NAFNet-LL.} We sample every 10th frame of the LIBERO demonstration episodes of the four suites from both cameras, apply a contamination layer with uniformly drawn family, severity S1--S3, seed, mode (persistent or dynamic), and time step, and train NAFNet-width32~\cite{chen2022simple} (encoder blocks 1/1/1/28, one middle block, decoder blocks 1/1/1/1) on $256{\times}256$ pairs with the negative PSNR loss, AdamW (learning rate $10^{-3}$, $\beta=(0.9,0.9)$, no weight decay), a cosine schedule to $10^{-7}$, batch size 16, and 40k iterations on one GPU. The held-out variants use the same data and recipe with one family removed.

\textbf{NAFNet-RD.} The same network and recipe trained on the 861 training pairs of the RainDrop dataset~\cite{qian2018attentive}. Each pair is rescaled by a random factor in $[256/480, 1]$, so that the whole photograph can appear at the scale of a LIBERO frame, then cropped to $256{\times}256$ and randomly flipped.

\textbf{Histoformer.} The official all-weather weights~\cite{sun2024restoring}, applied at the $256{\times}256$ input resolution of the policies. Our pipeline reproduces the published RainDrop test score (33.07\,dB / 0.9442 against 33.06\,dB / 0.9441).

\textbf{Image-quality evaluation.} Table~\ref{tab:restore_iqa} measures PSNR on the 307 RainDrop test pairs resized to a 256\,px short side and on 100 LIBERO demonstration frames from each camera with rendered raindrops at each level. In closed loop, every policy query logs PSNR and SSIM~\cite{wang2004image} of the received frame (contaminated or restored) against the clean render of the same simulator state.

\section{Fine-Tuning on Contaminated Demonstrations}
\label{app:ft}
We continue training from the released \pifive{} LIBERO checkpoint with the openpi training code and the official LIBERO dataset and normalization statistics, changing only the image inputs. Each training sample is left clean with probability 0.2; otherwise a family is drawn uniformly from the training families, a severity uniformly from S1--S3, and a camera assignment uniformly from both, external, and wrist, and the persistent \bench{} layer with a seed drawn from $[10^9, 2\cdot10^9)$, disjoint from the evaluation seeds, is applied to the selected camera(s) (the wrist camera uses the seed plus one). We train for 10{,}000 steps with batch size 32, AdamW with gradient clipping at 1.0, a cosine schedule with 500 warm-up steps from a peak learning rate of $2.5\cdot10^{-5}$ to $2.5\cdot10^{-6}$, and an EMA of the weights with decay 0.999, which is evaluated. Each run takes about 3.5\,h on one H200 GPU. The held-out variants use the same recipe with two families, and the $p_{\text{clean}}=0.5$ variant leaves each sample clean with probability 0.5. For $\pi_0$ we continue training from the released $\pi_0$ LIBERO checkpoint with the same data, augmentation, and schedule, and evaluate it with the official $\pi_0$ LIBERO client. Evaluation uses the official \pifive{} LIBERO client unchanged.

\section{Per-Suite Results}
\label{app:suites}
The tables below list the success rate of every evaluated condition per suite. Each cell is 500 episodes (10 tasks $\times$ 50 official initial states).

\onecolumn
\small
\begin{longtable}{l ccccc}
\caption{OpenVLA: success rate (\%) per suite for every evaluated condition (500 episodes per suite). \texttt{\_e$i$w$j$}: severity $i$ on the external and $j$ on the wrist camera; \texttt{dyn}/\texttt{dynh}: layer building up over the full/half step budget; \texttt{rf}: layer redrawn every frame; \texttt{sp}: photo-matched level P; \texttt{+}~front end.}\\
\toprule
Condition & Spatial & Object & Goal & Long & Avg. \\
\midrule
\endfirsthead
\toprule
Condition & Spatial & Object & Goal & Long & Avg. \\
\midrule
\endhead
\texttt{clean} & 84.4 & 87.2 & 75.6 & 52.8 & 75.0 \\
\texttt{condensation\_s1\_both} & 14.0 & 13.6 & 21.2 & 3.4 & 13.1 \\
\texttt{condensation\_s2\_both} & 0.4 & 1.6 & 3.8 & 0.0 & 1.5 \\
\texttt{condensation\_s3\_both} & 0.0 & 0.0 & 0.2 & 0.0 & 0.1 \\
\texttt{dust\_s1\_both} & 18.0 & 15.2 & 20.4 & 8.4 & 15.5 \\
\texttt{dust\_s2\_both} & 3.0 & 2.0 & 2.8 & 1.0 & 2.2 \\
\texttt{dust\_s3\_both} & 0.0 & 0.0 & 0.4 & 0.0 & 0.1 \\
\texttt{raindrop\_s1\_both} & 8.0 & 12.2 & 14.8 & 0.8 & 9.0 \\
\texttt{raindrop\_s2\_both} & 1.8 & 3.0 & 4.4 & 0.2 & 2.4 \\
\texttt{raindrop\_s3\_both} & 0.2 & 0.2 & 0.4 & 0.0 & 0.2 \\
\bottomrule
\end{longtable}

\begin{longtable}{l ccccc}
\caption{UniVLA: success rate (\%) per suite for every evaluated condition (500 episodes per suite). \texttt{\_e$i$w$j$}: severity $i$ on the external and $j$ on the wrist camera; \texttt{dyn}/\texttt{dynh}: layer building up over the full/half step budget; \texttt{rf}: layer redrawn every frame; \texttt{sp}: photo-matched level P; \texttt{+}~front end.}\\
\toprule
Condition & Spatial & Object & Goal & Long & Avg. \\
\midrule
\endfirsthead
\toprule
Condition & Spatial & Object & Goal & Long & Avg. \\
\midrule
\endhead
\texttt{clean} & 96.2 & 95.4 & 95.0 & 91.4 & 94.5 \\
\texttt{condensation\_s3\_both} & 0.0 & 0.0 & 0.6 & 0.0 & 0.2 \\
\texttt{dust\_s3\_both} & 0.2 & 1.2 & 9.6 & 0.0 & 2.8 \\
\texttt{raindrop\_s3\_both} & 0.4 & 1.4 & 1.0 & 0.0 & 0.7 \\
\bottomrule
\end{longtable}

\begin{longtable}{l ccccc}
\caption{OpenVLA-OFT: success rate (\%) per suite for every evaluated condition (500 episodes per suite). \texttt{\_e$i$w$j$}: severity $i$ on the external and $j$ on the wrist camera; \texttt{dyn}/\texttt{dynh}: layer building up over the full/half step budget; \texttt{rf}: layer redrawn every frame; \texttt{sp}: photo-matched level P; \texttt{+}~front end.}\\
\toprule
Condition & Spatial & Object & Goal & Long & Avg. \\
\midrule
\endfirsthead
\toprule
Condition & Spatial & Object & Goal & Long & Avg. \\
\midrule
\endhead
\texttt{clean} & 97.8 & 97.6 & 96.2 & 95.6 & 96.8 \\
\texttt{condensationR\_s1\_both} & 59.2 & 88.0 & 79.0 & 64.4 & 72.7 \\
\texttt{condensationR\_s2\_both} & 41.8 & 64.2 & 53.6 & 23.0 & 45.7 \\
\texttt{condensationR\_s3\_both} & 25.4 & 37.2 & 32.4 & 5.8 & 25.2 \\
\texttt{condensation\_s1\_both} & 59.6 & 78.6 & 67.6 & 44.4 & 62.6 \\
\texttt{condensation\_s2\_both} & 38.0 & 52.6 & 40.2 & 10.0 & 35.2 \\
\texttt{condensation\_s3\_both} & 19.6 & 31.0 & 21.4 & 0.6 & 18.2 \\
\texttt{dustR\_s1\_both} & 69.0 & 87.4 & 71.0 & 64.8 & 73.1 \\
\texttt{dustR\_s2\_both} & 27.8 & 56.8 & 25.4 & 18.2 & 32.1 \\
\texttt{dustR\_s3\_both} & 16.8 & 33.2 & 10.0 & 3.4 & 15.9 \\
\texttt{dust\_s1\_both} & 53.6 & 88.0 & 61.6 & 64.0 & 66.8 \\
\texttt{dust\_s2\_both} & 27.2 & 66.6 & 21.6 & 32.8 & 37.1 \\
\texttt{dust\_s3\_both} & 7.6 & 18.4 & 4.6 & 5.2 & 9.0 \\
\texttt{raindropR\_s1\_both} & 36.4 & 52.0 & 32.4 & 39.8 & 40.2 \\
\texttt{raindropR\_s2\_both} & 14.8 & 10.4 & 3.2 & 12.6 & 10.3 \\
\texttt{raindropR\_s3\_both} & 2.8 & 1.4 & 0.4 & 1.6 & 1.6 \\
\texttt{raindrop\_s1\_both} & 31.6 & 31.6 & 23.8 & 31.4 & 29.6 \\
\texttt{raindrop\_s2\_both} & 13.0 & 7.2 & 5.0 & 14.6 & 10.0 \\
\texttt{raindrop\_s3\_both} & 2.0 & 0.2 & 1.0 & 2.6 & 1.5 \\
\texttt{raindrop\_sp\_both} & 26.0 & 31.4 & 16.6 & 27.8 & 25.5 \\
\texttt{condensation\_s3\_ext} & 78.8 & 83.0 & 65.6 & 45.2 & 68.2 \\
\texttt{condensation\_s3\_wrist} & 59.2 & 73.8 & 65.4 & 51.2 & 62.4 \\
\texttt{dust\_s3\_ext} & 64.8 & 66.2 & 32.2 & 50.6 & 53.5 \\
\texttt{dust\_s3\_wrist} & 48.6 & 70.4 & 59.8 & 51.8 & 57.7 \\
\texttt{raindrop\_s3\_ext} & 68.8 & 80.6 & 39.2 & 39.4 & 57.0 \\
\texttt{raindrop\_s3\_wrist} & 26.8 & 22.6 & 22.6 & 24.2 & 24.1 \\
\texttt{condensation\_e0w1} & 77.2 & 90.8 & 84.2 & 82.8 & 83.8 \\
\texttt{condensation\_e0w2} & 65.8 & 81.4 & 74.0 & 64.6 & 71.5 \\
\texttt{condensation\_e1w0} & 93.0 & 97.8 & 90.6 & 81.4 & 90.7 \\
\texttt{condensation\_e1w2} & 47.6 & 66.6 & 55.2 & 27.6 & 49.3 \\
\texttt{condensation\_e1w3} & 43.0 & 55.6 & 46.2 & 19.2 & 41.0 \\
\texttt{condensation\_e2w0} & 88.8 & 93.6 & 79.6 & 62.6 & 81.2 \\
\texttt{condensation\_e2w1} & 46.0 & 65.8 & 53.6 & 22.2 & 46.9 \\
\texttt{condensation\_e2w3} & 31.4 & 46.6 & 34.2 & 4.2 & 29.1 \\
\texttt{condensation\_e3w1} & 34.0 & 46.4 & 34.8 & 9.0 & 31.1 \\
\texttt{condensation\_e3w2} & 27.0 & 34.0 & 29.6 & 3.2 & 23.5 \\
\texttt{dust\_e0w1} & 78.8 & 91.8 & 81.2 & 81.4 & 83.3 \\
\texttt{dust\_e0w2} & 63.6 & 82.4 & 72.6 & 67.2 & 71.5 \\
\texttt{dust\_e1w0} & 89.2 & 99.2 & 89.2 & 88.0 & 91.4 \\
\texttt{dust\_e1w2} & 41.8 & 77.6 & 45.8 & 52.8 & 54.5 \\
\texttt{dust\_e1w3} & 27.0 & 66.4 & 37.8 & 36.6 & 42.0 \\
\texttt{dust\_e2w0} & 81.0 & 96.0 & 68.2 & 71.0 & 79.1 \\
\texttt{dust\_e2w1} & 40.4 & 76.0 & 30.8 & 38.8 & 46.5 \\
\texttt{dust\_e2w3} & 16.4 & 56.2 & 15.8 & 19.8 & 27.1 \\
\texttt{dust\_e3w1} & 21.4 & 49.8 & 7.4 & 22.8 & 25.4 \\
\texttt{dust\_e3w2} & 12.6 & 34.2 & 5.6 & 13.6 & 16.5 \\
\texttt{raindrop\_e0w1} & 65.0 & 65.4 & 62.4 & 69.4 & 65.6 \\
\texttt{raindrop\_e0w2} & 47.6 & 44.6 & 40.8 & 47.2 & 45.1 \\
\texttt{raindrop\_e1w0} & 83.4 & 97.2 & 73.2 & 72.2 & 81.5 \\
\texttt{raindrop\_e1w2} & 18.0 & 12.0 & 13.8 & 17.6 & 15.4 \\
\texttt{raindrop\_e1w3} & 5.6 & 4.2 & 5.2 & 10.2 & 6.3 \\
\texttt{raindrop\_e2w0} & 79.0 & 92.0 & 57.4 & 61.0 & 72.4 \\
\texttt{raindrop\_e2w1} & 26.2 & 23.0 & 13.2 & 24.6 & 21.8 \\
\texttt{raindrop\_e2w3} & 5.4 & 1.2 & 2.6 & 5.8 & 3.8 \\
\texttt{raindrop\_e3w1} & 22.0 & 8.0 & 5.6 & 13.8 & 12.4 \\
\texttt{raindrop\_e3w2} & 8.0 & 1.2 & 1.0 & 6.6 & 4.2 \\
\texttt{condensation\_s3\_both\_dyn} & 91.0 & 96.4 & 86.8 & 86.8 & 90.3 \\
\texttt{condensation\_s3\_both\_dynh} & 53.0 & 63.8 & 48.6 & 15.0 & 45.1 \\
\texttt{dust\_s3\_both\_dyn} & 76.2 & 92.2 & 60.6 & 64.2 & 73.3 \\
\texttt{dust\_s3\_both\_dynh} & 31.4 & 56.0 & 30.2 & 28.8 & 36.6 \\
\texttt{raindrop\_s3\_both\_dyn} & 67.8 & 70.4 & 44.6 & 42.6 & 56.4 \\
\texttt{raindrop\_s3\_both\_dynh} & 33.8 & 24.2 & 17.0 & 11.6 & 21.7 \\
\texttt{blackout\_s3\_ext} & 41.0 & 74.0 & 17.6 & 15.0 & 36.9 \\
\texttt{blackout\_s3\_wrist} & 8.6 & 6.6 & 7.2 & 5.0 & 6.9 \\
\texttt{clean + histoformer} & 97.2 & 97.0 & 96.8 & 96.4 & 96.9 \\
\texttt{clean + nafnet} & 98.0 & 97.4 & 96.4 & 93.2 & 96.3 \\
\texttt{condensation\_s3\_both + histoformer} & 12.6 & 21.4 & 8.4 & 0.0 & 10.6 \\
\texttt{condensation\_s3\_both + nafnet} & 95.8 & 99.0 & 98.6 & 91.4 & 96.2 \\
\texttt{condensation\_s3\_both + nafnet\_ho} & 16.4 & 29.8 & 21.6 & 0.4 & 17.1 \\
\texttt{dust\_s3\_both + histoformer} & 7.0 & 19.4 & 5.2 & 7.4 & 9.8 \\
\texttt{dust\_s3\_both + nafnet} & 96.2 & 98.8 & 97.0 & 94.8 & 96.7 \\
\texttt{dust\_s3\_both + nafnet\_hodust} & 4.4 & 13.8 & 2.4 & 8.4 & 7.3 \\
\texttt{raindrop\_s3\_both + histoformer} & 2.2 & 0.0 & 1.4 & 2.2 & 1.5 \\
\texttt{raindrop\_s3\_both + nafnet} & 81.4 & 93.8 & 88.4 & 64.0 & 81.9 \\
\texttt{raindrop\_s3\_both + nafnet\_horain} & 1.4 & 0.0 & 0.6 & 2.8 & 1.2 \\
\bottomrule
\end{longtable}

\begin{longtable}{l ccccc}
\caption{$\pi_0$-FAST: success rate (\%) per suite for every evaluated condition (500 episodes per suite). \texttt{\_e$i$w$j$}: severity $i$ on the external and $j$ on the wrist camera; \texttt{dyn}/\texttt{dynh}: layer building up over the full/half step budget; \texttt{rf}: layer redrawn every frame; \texttt{sp}: photo-matched level P; \texttt{+}~front end.}\\
\toprule
Condition & Spatial & Object & Goal & Long & Avg. \\
\midrule
\endfirsthead
\toprule
Condition & Spatial & Object & Goal & Long & Avg. \\
\midrule
\endhead
\texttt{clean} & 95.2 & 95.4 & 86.2 & 59.2 & 84.0 \\
\texttt{condensationR\_s1\_both} & 83.6 & 93.2 & 72.2 & 41.8 & 72.7 \\
\texttt{condensationR\_s2\_both} & 66.0 & 88.4 & 53.2 & 31.6 & 59.8 \\
\texttt{condensationR\_s3\_both} & 38.6 & 64.0 & 40.2 & 14.0 & 39.2 \\
\texttt{condensation\_s1\_both} & 86.6 & 92.2 & 66.0 & 36.6 & 70.4 \\
\texttt{condensation\_s2\_both} & 70.0 & 79.4 & 51.0 & 16.0 & 54.1 \\
\texttt{condensation\_s3\_both} & 44.0 & 29.8 & 30.8 & 2.6 & 26.8 \\
\texttt{dustR\_s1\_both} & 72.2 & 90.2 & 66.4 & 43.2 & 68.0 \\
\texttt{dustR\_s2\_both} & 26.6 & 43.8 & 37.6 & 26.8 & 33.7 \\
\texttt{dustR\_s3\_both} & 12.6 & 11.4 & 17.4 & 16.6 & 14.5 \\
\texttt{dust\_s1\_both} & 70.6 & 92.4 & 64.0 & 42.6 & 67.4 \\
\texttt{dust\_s2\_both} & 33.4 & 49.2 & 44.2 & 30.2 & 39.3 \\
\texttt{dust\_s3\_both} & 1.6 & 0.2 & 5.6 & 10.0 & 4.4 \\
\texttt{raindropR\_s1\_both} & 70.8 & 68.2 & 62.0 & 33.8 & 58.7 \\
\texttt{raindropR\_s2\_both} & 43.8 & 49.6 & 35.4 & 18.0 & 36.7 \\
\texttt{raindropR\_s3\_both} & 18.4 & 33.8 & 14.8 & 5.4 & 18.1 \\
\texttt{raindrop\_s1\_both} & 68.8 & 69.2 & 66.0 & 34.2 & 59.6 \\
\texttt{raindrop\_s2\_both} & 52.0 & 50.4 & 45.4 & 20.0 & 42.0 \\
\texttt{raindrop\_s3\_both} & 24.8 & 33.2 & 21.4 & 6.0 & 21.4 \\
\bottomrule
\end{longtable}

\begin{longtable}{l ccccc}
\caption{$\pi_0$: success rate (\%) per suite for every evaluated condition (500 episodes per suite). \texttt{\_e$i$w$j$}: severity $i$ on the external and $j$ on the wrist camera; \texttt{dyn}/\texttt{dynh}: layer building up over the full/half step budget; \texttt{rf}: layer redrawn every frame; \texttt{sp}: photo-matched level P; \texttt{+}~front end.}\\
\toprule
Condition & Spatial & Object & Goal & Long & Avg. \\
\midrule
\endfirsthead
\toprule
Condition & Spatial & Object & Goal & Long & Avg. \\
\midrule
\endhead
\texttt{clean} & 96.6 & 97.8 & 94.2 & 81.4 & 92.5 \\
\texttt{condensationR\_s1\_both} & 91.4 & 92.8 & 82.8 & 65.0 & 83.0 \\
\texttt{condensationR\_s2\_both} & 80.2 & 85.8 & 73.4 & 44.4 & 71.0 \\
\texttt{condensationR\_s3\_both} & 51.8 & 68.2 & 61.6 & 18.6 & 50.1 \\
\texttt{condensation\_s1\_both} & 86.8 & 91.0 & 73.6 & 47.4 & 74.7 \\
\texttt{condensation\_s2\_both} & 64.2 & 78.2 & 59.0 & 13.4 & 53.7 \\
\texttt{condensation\_s3\_both} & 46.4 & 55.4 & 46.8 & 3.6 & 38.1 \\
\texttt{dustR\_s1\_both} & 83.0 & 94.0 & 81.2 & 57.6 & 79.0 \\
\texttt{dustR\_s2\_both} & 62.8 & 75.6 & 61.4 & 23.8 & 55.9 \\
\texttt{dustR\_s3\_both} & 52.0 & 58.6 & 54.0 & 11.6 & 44.1 \\
\texttt{dust\_s1\_both} & 79.8 & 94.6 & 84.8 & 60.8 & 80.0 \\
\texttt{dust\_s2\_both} & 65.8 & 87.6 & 73.0 & 38.0 & 66.1 \\
\texttt{dust\_s3\_both} & 36.4 & 41.4 & 58.2 & 19.6 & 38.9 \\
\texttt{raindropR\_s1\_both} & 65.2 & 72.2 & 63.8 & 40.0 & 60.3 \\
\texttt{raindropR\_s2\_both} & 38.2 & 42.4 & 36.4 & 13.0 & 32.5 \\
\texttt{raindropR\_s3\_both} & 19.4 & 21.6 & 21.6 & 2.8 & 16.4 \\
\texttt{raindrop\_s1\_both} & 69.8 & 68.2 & 57.2 & 40.0 & 58.8 \\
\texttt{raindrop\_s2\_both} & 44.2 & 45.4 & 43.8 & 18.2 & 37.9 \\
\texttt{raindrop\_s3\_both} & 21.6 & 25.0 & 19.2 & 4.6 & 17.6 \\
\texttt{raindrop\_sp\_both} & 74.6 & 65.0 & 56.8 & 42.6 & 59.8 \\
\texttt{condensation\_s3\_ext} & 83.4 & 75.4 & 63.2 & 42.2 & 66.1 \\
\texttt{condensation\_s3\_wrist} & 55.6 & 81.2 & 63.4 & 18.0 & 54.6 \\
\texttt{dust\_s3\_ext} & 91.6 & 91.8 & 80.8 & 72.4 & 84.2 \\
\texttt{dust\_s3\_wrist} & 41.2 & 72.4 & 64.0 & 17.8 & 48.9 \\
\texttt{raindrop\_s3\_ext} & 92.8 & 90.0 & 73.8 & 56.2 & 78.2 \\
\texttt{raindrop\_s3\_wrist} & 36.0 & 41.6 & 33.0 & 17.2 & 32.0 \\
\texttt{condensation\_e0w1} & 85.0 & 93.8 & 77.2 & 49.2 & 76.3 \\
\texttt{condensation\_e0w2} & 68.8 & 90.4 & 68.0 & 29.6 & 64.2 \\
\texttt{condensation\_e1w0} & 94.8 & 95.6 & 85.4 & 66.8 & 85.7 \\
\texttt{condensation\_e1w2} & 67.6 & 85.6 & 64.4 & 23.0 & 60.2 \\
\texttt{condensation\_e1w3} & 53.6 & 75.2 & 64.4 & 12.6 & 51.5 \\
\texttt{condensation\_e2w0} & 90.4 & 86.8 & 74.0 & 50.2 & 75.4 \\
\texttt{condensation\_e2w1} & 82.4 & 88.6 & 68.8 & 27.8 & 66.9 \\
\texttt{condensation\_e2w3} & 46.4 & 68.4 & 56.6 & 5.8 & 44.3 \\
\texttt{condensation\_e3w1} & 75.4 & 79.2 & 58.2 & 16.2 & 57.3 \\
\texttt{condensation\_e3w2} & 58.4 & 70.2 & 47.2 & 8.0 & 46.0 \\
\texttt{dust\_e0w1} & 79.0 & 93.6 & 87.4 & 57.6 & 79.4 \\
\texttt{dust\_e0w2} & 62.4 & 89.2 & 81.6 & 42.6 & 69.0 \\
\texttt{dust\_e1w0} & 96.6 & 97.0 & 92.0 & 83.6 & 92.3 \\
\texttt{dust\_e1w2} & 66.0 & 88.6 & 75.8 & 40.2 & 67.7 \\
\texttt{dust\_e1w3} & 43.6 & 73.0 & 65.8 & 21.4 & 51.0 \\
\texttt{dust\_e2w0} & 95.6 & 96.4 & 88.2 & 78.2 & 89.6 \\
\texttt{dust\_e2w1} & 78.8 & 92.4 & 82.2 & 55.8 & 77.3 \\
\texttt{dust\_e2w3} & 38.8 & 65.2 & 62.0 & 20.6 & 46.7 \\
\texttt{dust\_e3w1} & 79.0 & 90.6 & 73.8 & 50.0 & 73.4 \\
\texttt{dust\_e3w2} & 60.4 & 75.0 & 68.8 & 36.4 & 60.2 \\
\texttt{raindrop\_e0w1} & 72.2 & 75.4 & 69.0 & 50.4 & 66.8 \\
\texttt{raindrop\_e0w2} & 55.6 & 58.8 & 55.6 & 27.4 & 49.4 \\
\texttt{raindrop\_e1w0} & 96.6 & 97.6 & 87.4 & 72.8 & 88.6 \\
\texttt{raindrop\_e1w2} & 50.8 & 51.4 & 47.2 & 23.6 & 43.3 \\
\texttt{raindrop\_e1w3} & 29.4 & 34.4 & 28.4 & 12.6 & 26.2 \\
\texttt{raindrop\_e2w0} & 95.2 & 95.4 & 85.0 & 67.0 & 85.7 \\
\texttt{raindrop\_e2w1} & 60.4 & 65.8 & 55.8 & 31.0 & 53.3 \\
\texttt{raindrop\_e2w3} & 25.6 & 26.8 & 24.4 & 7.6 & 21.1 \\
\texttt{raindrop\_e3w1} & 58.4 & 62.8 & 48.6 & 20.2 & 47.5 \\
\texttt{raindrop\_e3w2} & 40.0 & 42.8 & 33.4 & 11.0 & 31.8 \\
\texttt{condensation\_s3\_both\_dyn} & 93.2 & 95.8 & 86.0 & 70.0 & 86.3 \\
\texttt{condensation\_s3\_both\_dynh} & 67.0 & 78.4 & 65.2 & 15.6 & 56.6 \\
\texttt{dust\_s3\_both\_dyn} & 80.8 & 93.2 & 83.6 & 55.6 & 78.3 \\
\texttt{dust\_s3\_both\_dynh} & 60.6 & 73.0 & 75.8 & 35.0 & 61.1 \\
\texttt{raindrop\_s3\_both\_dyn} & 72.2 & 84.2 & 70.6 & 38.6 & 66.4 \\
\texttt{raindrop\_s3\_both\_dynh} & 54.4 & 62.2 & 52.4 & 19.8 & 47.2 \\
\texttt{blackout\_s3\_ext} & 52.0 & 64.2 & 47.4 & 14.0 & 44.4 \\
\texttt{blackout\_s3\_wrist} & 9.2 & 3.4 & 12.0 & 0.2 & 6.2 \\
\texttt{clean + nafnet} & 97.6 & 97.6 & 93.4 & 81.4 & 92.5 \\
\texttt{condensation\_s3\_both + nafnet} & 98.2 & 98.4 & 92.8 & 79.6 & 92.3 \\
\texttt{dust\_s3\_both + nafnet} & 97.4 & 97.6 & 94.6 & 80.6 & 92.6 \\
\texttt{raindrop\_s3\_both + nafnet} & 96.2 & 96.4 & 91.2 & 70.0 & 88.5 \\
\bottomrule
\end{longtable}

\begin{longtable}{l ccccc}
\caption{\pifive{}: success rate (\%) per suite for every evaluated condition (500 episodes per suite). \texttt{\_e$i$w$j$}: severity $i$ on the external and $j$ on the wrist camera; \texttt{dyn}/\texttt{dynh}: layer building up over the full/half step budget; \texttt{rf}: layer redrawn every frame; \texttt{sp}: photo-matched level P; \texttt{+}~front end.}\\
\toprule
Condition & Spatial & Object & Goal & Long & Avg. \\
\midrule
\endfirsthead
\toprule
Condition & Spatial & Object & Goal & Long & Avg. \\
\midrule
\endhead
\texttt{clean} & 98.6 & 98.0 & 97.6 & 93.0 & 96.8 \\
\texttt{condensationR\_s1\_both} & 94.0 & 98.6 & 89.6 & 82.8 & 91.3 \\
\texttt{condensationR\_s2\_both} & 61.4 & 78.8 & 59.8 & 48.4 & 62.1 \\
\texttt{condensationR\_s3\_both} & 20.0 & 35.2 & 42.4 & 4.6 & 25.6 \\
\texttt{condensation\_s1\_both} & 93.2 & 96.2 & 90.0 & 60.0 & 84.9 \\
\texttt{condensation\_s2\_both} & 56.2 & 84.4 & 61.0 & 10.6 & 53.1 \\
\texttt{condensation\_s3\_both} & 15.0 & 32.6 & 31.2 & 1.0 & 20.0 \\
\texttt{dustR\_s1\_both} & 87.8 & 97.4 & 87.4 & 75.6 & 87.1 \\
\texttt{dustR\_s2\_both} & 39.2 & 85.6 & 55.8 & 36.2 & 54.2 \\
\texttt{dustR\_s3\_both} & 16.2 & 59.8 & 39.2 & 19.0 & 33.6 \\
\texttt{dust\_s1\_both} & 89.2 & 96.4 & 95.2 & 80.0 & 90.2 \\
\texttt{dust\_s2\_both} & 54.2 & 93.0 & 79.6 & 53.8 & 70.2 \\
\texttt{dust\_s3\_both} & 10.4 & 51.2 & 45.4 & 21.4 & 32.1 \\
\texttt{raindropR\_s1\_both} & 92.2 & 94.8 & 84.0 & 77.6 & 87.2 \\
\texttt{raindropR\_s2\_both} & 63.8 & 85.4 & 57.2 & 37.4 & 61.0 \\
\texttt{raindropR\_s3\_both} & 26.6 & 52.2 & 27.4 & 10.4 & 29.2 \\
\texttt{raindrop\_s1\_both} & 88.4 & 95.8 & 85.4 & 77.0 & 86.7 \\
\texttt{raindrop\_s2\_both} & 66.0 & 85.8 & 64.4 & 45.8 & 65.5 \\
\texttt{raindrop\_s3\_both} & 22.8 & 50.6 & 31.4 & 11.0 & 29.0 \\
\texttt{raindrop\_sp\_both} & 87.8 & 92.4 & 74.2 & 68.6 & 80.8 \\
\texttt{condensation\_s3\_ext} & 95.0 & 97.8 & 93.6 & 63.2 & 87.4 \\
\texttt{condensation\_s3\_wrist} & 26.8 & 75.2 & 51.0 & 21.0 & 43.5 \\
\texttt{dust\_s3\_ext} & 94.8 & 98.2 & 95.6 & 78.6 & 91.8 \\
\texttt{dust\_s3\_wrist} & 34.2 & 96.0 & 69.8 & 51.2 & 62.8 \\
\texttt{raindrop\_s3\_ext} & 91.4 & 95.8 & 87.8 & 64.6 & 84.9 \\
\texttt{raindrop\_s3\_wrist} & 62.2 & 86.6 & 59.8 & 59.4 & 67.0 \\
\texttt{condensation\_e0w1} & 94.6 & 97.2 & 90.6 & 77.8 & 90.1 \\
\texttt{condensation\_e0w2} & 61.2 & 93.0 & 70.2 & 43.6 & 67.0 \\
\texttt{condensation\_e1w0} & 98.4 & 99.2 & 96.6 & 89.2 & 95.9 \\
\texttt{condensation\_e1w2} & 64.8 & 93.2 & 68.2 & 23.8 & 62.5 \\
\texttt{condensation\_e1w3} & 24.4 & 78.6 & 51.2 & 7.6 & 40.5 \\
\texttt{condensation\_e2w0} & 97.4 & 98.2 & 97.8 & 78.8 & 93.1 \\
\texttt{condensation\_e2w1} & 90.6 & 97.2 & 84.6 & 37.8 & 77.6 \\
\texttt{condensation\_e2w3} & 21.6 & 57.8 & 43.4 & 1.8 & 31.2 \\
\texttt{condensation\_e3w1} & 82.6 & 91.0 & 75.8 & 19.0 & 67.1 \\
\texttt{condensation\_e3w2} & 47.2 & 64.4 & 50.8 & 4.6 & 41.8 \\
\texttt{dust\_e0w1} & 89.0 & 97.8 & 92.8 & 86.0 & 91.4 \\
\texttt{dust\_e0w2} & 63.8 & 97.6 & 82.8 & 70.4 & 78.7 \\
\texttt{dust\_e1w0} & 98.6 & 99.0 & 96.4 & 89.6 & 95.9 \\
\texttt{dust\_e1w2} & 60.8 & 96.8 & 85.2 & 64.2 & 76.8 \\
\texttt{dust\_e1w3} & 30.8 & 93.8 & 72.8 & 42.4 & 60.0 \\
\texttt{dust\_e2w0} & 98.2 & 97.2 & 98.0 & 86.4 & 95.0 \\
\texttt{dust\_e2w1} & 86.0 & 97.8 & 91.8 & 69.0 & 86.2 \\
\texttt{dust\_e2w3} & 20.8 & 82.8 & 64.8 & 35.0 & 50.9 \\
\texttt{dust\_e3w1} & 69.8 & 90.4 & 86.2 & 49.4 & 74.0 \\
\texttt{dust\_e3w2} & 36.4 & 74.6 & 66.2 & 32.6 & 52.5 \\
\texttt{raindrop\_e0w1} & 94.8 & 96.8 & 91.8 & 91.4 & 93.7 \\
\texttt{raindrop\_e0w2} & 87.2 & 94.6 & 81.6 & 81.2 & 86.2 \\
\texttt{raindrop\_e1w0} & 95.4 & 99.0 & 96.4 & 87.0 & 94.5 \\
\texttt{raindrop\_e1w2} & 78.2 & 92.6 & 73.0 & 64.2 & 77.0 \\
\texttt{raindrop\_e1w3} & 48.2 & 75.2 & 49.8 & 38.2 & 52.9 \\
\texttt{raindrop\_e2w0} & 94.8 & 98.4 & 93.0 & 82.8 & 92.3 \\
\texttt{raindrop\_e2w1} & 82.8 & 92.0 & 78.4 & 61.0 & 78.6 \\
\texttt{raindrop\_e2w3} & 40.0 & 67.0 & 40.4 & 25.0 & 43.1 \\
\texttt{raindrop\_e3w1} & 68.8 & 85.2 & 66.4 & 37.0 & 64.4 \\
\texttt{raindrop\_e3w2} & 51.4 & 76.0 & 49.6 & 26.2 & 50.8 \\
\texttt{condensation\_s3\_both\_dyn} & 92.8 & 96.6 & 90.4 & 76.8 & 89.2 \\
\texttt{condensation\_s3\_both\_dynh} & 52.6 & 54.8 & 59.8 & 6.8 & 43.5 \\
\texttt{dust\_s3\_both\_dyn} & 78.2 & 95.4 & 91.2 & 70.0 & 83.7 \\
\texttt{dust\_s3\_both\_dynh} & 34.6 & 71.6 & 73.4 & 46.0 & 56.4 \\
\texttt{raindrop\_s3\_both\_dyn} & 86.4 & 95.0 & 80.8 & 70.4 & 83.2 \\
\texttt{raindrop\_s3\_both\_dynh} & 58.2 & 86.2 & 62.0 & 34.6 & 60.3 \\
\texttt{blackout\_s3\_ext} & 51.2 & 72.0 & 71.2 & 13.0 & 51.9 \\
\texttt{blackout\_s3\_wrist} & 0.0 & 0.0 & 10.0 & 0.0 & 2.5 \\
\texttt{clean + histoformer} & 98.8 & 99.0 & 97.2 & 92.8 & 97.0 \\
\texttt{clean + nafnet} & 98.0 & 99.2 & 97.8 & 92.0 & 96.8 \\
\texttt{clean + nafnet\_rd} & 97.4 & 98.2 & 98.4 & 91.8 & 96.5 \\
\texttt{condensationR\_s3\_both + nafnet} & 61.6 & 74.0 & 50.8 & 53.4 & 60.0 \\
\texttt{condensation\_s3\_both + histoformer} & 7.6 & 26.0 & 15.8 & 0.0 & 12.4 \\
\texttt{condensation\_s3\_both + nafnet} & 98.4 & 98.6 & 97.2 & 93.0 & 96.8 \\
\texttt{condensation\_s3\_both + nafnet\_ho} & 15.6 & 31.8 & 29.8 & 0.4 & 19.4 \\
\texttt{dustR\_s3\_both + nafnet} & 51.2 & 83.8 & 63.2 & 36.6 & 58.7 \\
\texttt{dust\_s3\_both + histoformer} & 12.2 & 51.6 & 48.4 & 23.6 & 34.0 \\
\texttt{dust\_s3\_both + nafnet} & 99.0 & 98.2 & 97.6 & 92.4 & 96.8 \\
\texttt{dust\_s3\_both + nafnet\_ho} & 99.2 & 98.6 & 96.8 & 93.2 & 97.0 \\
\texttt{dust\_s3\_both + nafnet\_hodust} & 14.0 & 48.0 & 51.6 & 27.6 & 35.3 \\
\texttt{raindropR\_s3\_both + nafnet} & 94.6 & 97.4 & 94.4 & 81.4 & 92.0 \\
\texttt{raindrop\_s3\_both + histoformer} & 25.4 & 50.2 & 32.4 & 16.2 & 31.1 \\
\texttt{raindrop\_s3\_both + nafnet} & 97.4 & 98.6 & 94.6 & 85.0 & 93.9 \\
\texttt{raindrop\_s3\_both + nafnet\_ho} & 97.0 & 98.2 & 96.4 & 89.8 & 95.4 \\
\texttt{raindrop\_s3\_both + nafnet\_horain} & 22.4 & 46.8 & 23.8 & 8.0 & 25.3 \\
\texttt{raindrop\_s3\_both + nafnet\_rd} & 26.8 & 52.0 & 30.8 & 13.0 & 30.7 \\
\bottomrule
\end{longtable}

\end{document}